\pdfoutput=1
\PassOptionsToPackage{table}{xcolor}
\documentclass{article}

\usepackage{iclr2027_conference,times}
\usepackage{amsmath,amssymb}
\usepackage{booktabs}
\usepackage{graphicx}
\usepackage{wrapfig}
\usepackage{float}
\usepackage{flafter}
\usepackage{placeins}
\usepackage{xcolor}
\usepackage{url}
\usepackage[hidelinks]{hyperref}
\usepackage[capitalize,noabbrev]{cleveref}

\newcommand{\method}{\textsc{Spar}}
\newcommand{\methodscalar}{\textsc{Spar-Scalar}}
\newcommand{\methodtabscalar}{\method{} (\textit{Scalar})}
\newcommand{\methodtabours}{\method{} (\textit{Ours})}
\newcommand{\vqavtwo}{VQAv2}
\newcommand{\aokvqa}{A-OKVQA}
\newcommand{\aurc}{AURC}
\newcommand{\revised}[1]{#1}

\definecolor{oursrow}{HTML}{EAF4FA}
\providecommand{\GThreeMethodMacroAURC}{0.2076}
\providecommand{\GThreeBaselineMacroAURC}{0.2234}
\providecommand{\GThreeRelativeReduction}{7.05\%}

\providecommand{\GThreeMethodAUROC}{0.8872}
\providecommand{\GThreeBaselineAUROC}{0.8610}

\providecommand{\GFourScaleScenarios}{16}

\providecommand{\TaskTenMethodMacroAURC}{0.2013}

\providecommand{\TaskTenBestBaselineMacroAURC}{0.2179}

\providecommand{\TaskTenSCoOPMacroAURC}{0.2707}

\providecommand{\TaskTenCostRatio}{10.1\ensuremath{\times}}

\providecommand{\TaskElevenMethodMacroAURC}{0.2211}
\providecommand{\TaskElevenBestExternalMacroAURC}{0.2305}

\providecommand{\TaskElevenBestExternalGain}{4.06\%}

\providecommand{\TaskElevenSCoOPGain}{18.32\%}

\providecommand{\TaskTwelveKLEGain}{39.99\%}
\providecommand{\TaskTwelveSGDGain}{33.27\%}

\providecommand{\TaskThirteenScaleModels}{7}

\providecommand{\TaskThirteenScaleMinimum}{4B}
\providecommand{\TaskThirteenScaleMaximum}{90B}
\providecommand{\TaskThirteenScaleFamilies}{4}

\providecommand{\TaskThirteenScaleAggregateGain}{6.71\%}

\newcommand{\TaskSeventeenCapacityMatchedAURC}{0.2217}
\newcommand{\TaskSeventeenCapacitySparAURC}{0.2076}
\newcommand{\TaskSeventeenCapacityMatchedGain}{6.35\%}
\newcommand{\TaskSeventeenCapacityMatchedAUROCGain}{0.0254}
\newcommand{\TaskSeventeenCapacityMatchedAUROC}{0.8618}
\newcommand{\TaskSeventeenCapacitySparAUROC}{0.8872}
\newcommand{\TaskSeventeenCapacityBootstrapLow}{0.0127}
\newcommand{\TaskSeventeenCapacityBootstrapHigh}{0.0154}

\newcommand{\TaskSeventeenDeploymentMinGain}{6.84\%}
\newcommand{\TaskSeventeenDeploymentMaxGain}{7.18\%}
\newcommand{\TaskSeventeenCorrectnessMinGain}{7.05\%}
\newcommand{\TaskSeventeenCorrectnessMaxGain}{10.42\%}

\newcommand{\TaskTwentySixSparAURC}{0.4277}
\newcommand{\TaskTwentySixConsensusAURC}{0.4351}

\newcommand{\TaskTwentySixRelativeReduction}{1.70\%}
\newcommand{\TaskTwentySixBootstrapLow}{0.97\%}
\newcommand{\TaskTwentySixBootstrapHigh}{2.42\%}
\newcommand{\TaskTwentySixFocalWins}{3}
\newcommand{\TaskTwentySixFocalCells}{4}

\title{SPAR: Learning VLM Risk from Structured Peer Agreement}
\author{Yuyang Liu, Meng Cao, Jian Zhang, Haoze Zhao\\
Mohamed bin Zayed University of Artificial Intelligence\\
\texttt{\{yuyang.liu,meng.cao,jian.zhang,haoze.zhao\}@mbzuai.ac.ae}}
\hypersetup{
  pdftitle={SPAR: Learning VLM Risk from Structured Peer Agreement},
  pdfauthor={Yuyang Liu, Meng Cao, Jian Zhang, Haoze Zhao}
}
\date{}

\iclrfinalcopy
\begin{document}
\maketitle

\begin{abstract}
Vision--language models can be confidently wrong, and their confidence scales
transfer poorly across architectures and tasks. \revised{We study
\emph{fixed-focal selective prediction}, where heterogeneous peers help decide
whether to accept or abstain on the fixed answer of a designated model (the
\emph{focal VLM}).} Common
multi-VLM
uncertainty scores compress this evidence into scalar agreement, even though
the same mean disagreement can arise when peers agree with one another but
oppose the focal answer, or when they disagree among themselves. We introduce
\method{}, a \textbf{S}tructured \textbf{P}eer-\textbf{A}greement-based
\textbf{R}isk estimator for fixed-focal selective prediction. It decomposes focal
disagreement into focal isolation and peer ambiguity, and combines this decomposition
with relative peer confidence.
Percentile-rank alignment makes continuous features comparable across
models and datasets, allowing a single risk scorer to be applied
unchanged across different settings.
Across five focal VLMs and three multimodal benchmarks, \method{} achieves the
best aggregate AURC and consistently outperforms the evaluated peer-based and
repeated-sampling alternatives. Under simultaneous model-family and dataset
shift, it reduces macro-AURC by \GThreeRelativeReduction{} over the strongest
baseline (Consensus Entropy), with gains in every setting, while achieving up to
a \TaskTenCostRatio{} generation-time speedup over the strongest
repeated-sampling comparison.
Structured peer agreement thus provides a transferable signal for selective VLM prediction.
We~have released the code at
\href{https://github.com/Leo-Yuyang/SPAR}{\textcolor[HTML]{0645AD}{https://github.com/Leo-Yuyang/SPAR}}.

\end{abstract}

\section{Introduction}
\label{sec:iclr-introduction}

\begin{wrapfigure}{r}{0.52\textwidth}
  \vspace{-3.88\baselineskip}
  \centering
  \includegraphics[width=\linewidth]{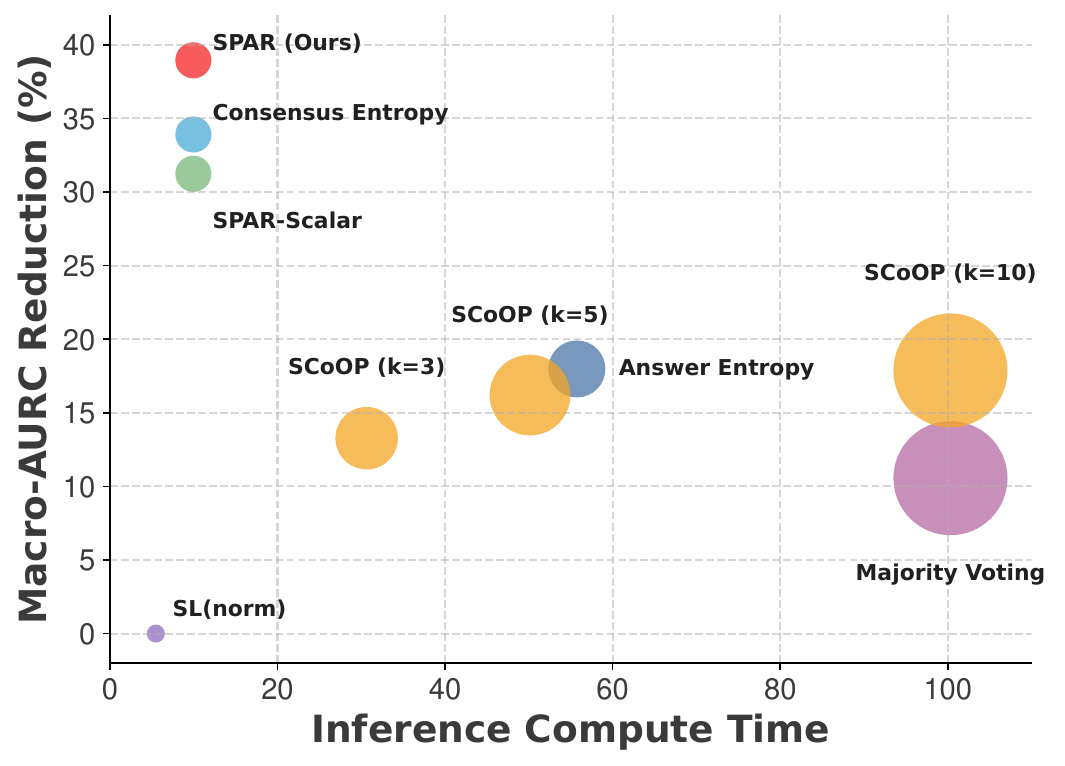}
  \caption{\protect\raggedright The x-axis shows total VLM inference time per example (seconds),
  and the y-axis shows macro-\aurc{} reduction relative to \mbox{SL(norm)}.
  Marker size denotes the total number of VLM inference calls per example.}
  \label{fig:efficiency-bubble}
\end{wrapfigure}

Vision--language models (VLMs) can produce fluent, plausible answers even when
they misread the image or fail to ground the question. In high-stakes domains
such as medicine, law, and transportation, an incorrect response can misdirect
consequential decisions, making it essential to identify risky answers and
abstain. Selective prediction provides this safeguard by ranking answers
according to failure risk and abstaining when that risk is high
~\citep{geifman2017selective,whitehead2022reliable,
wieczorek2026variationalvqa,sarkar2026mapapsp}. \revised{We study
\emph{fixed-focal selective prediction}, where the \emph{focal VLM} is the
designated model whose fixed answer is scored for acceptance or abstention,
while peer VLMs provide comparative evidence without changing it.} This interface cleanly
separates risk estimation from answer generation. To transfer beyond its
training setting, the risk scorer must remain effective when the focal model
family and dataset both change.

Existing failure detectors estimate reliability from response consistency
across proxy-generated question rephrasings~\citep{khan2024consistency},
learned representations~\citep{lafon2025vilu,kogilathota2026halp},
evidential features~\citep{huang2026euq}, or attention statistics
~\citep{hoang2026pas}. These methods provide useful uncertainty signals, but
often require repeated queries, model-specific internal access, or an
auxiliary learned model. Multi-model methods instead exploit independent VLM
judgments for verification, abstention, answer selection, or routing
~\citep{sun2024crosscheck,zhang2026consensus,yu2026scoop,zhang2026agora}.
Aggregation and routing, however, can change the prediction being evaluated.
When the focal answer must remain fixed, a common approach is to compress peer
evidence into a scalar consensus score
~\citep{zhang2026consensus,yu2026scoop}. This leaves a fundamental question:
can a single query to each of a few heterogeneous VLMs provide a unified and
transferable risk signal for a focal answer?

The key limitation of mean focal--peer disagreement is that it only captures
magnitude but not structure. It measures the average disagreement between the
focal answer and the peer predictions but does not describe how the peer
predictions relate to one another. The
same mean focal--peer disagreement can reflect either coherent peer opposition
to the focal answer or inconsistency within the peer models. Although
indistinguishable to a scalar score, these structures may provide different
evidence of focal error. Recent semantic uncertainty estimators likewise
preserve structure among sampled answers using semantic-similarity kernels,
weighted graphs, or hierarchical encoding trees
~\citep{nikitin2024kle,li2025semanticgraphdensity,zhao2026sese}. Related LVLM
work further shows that varied but coherent responses and directly
contradictory responses represent different kinds of uncertainty
~\citep{shi2026inconsistency}. Thus, estimating focal error should use both
focal--peer disagreement and peer--peer agreement instead of compressing the
peer evidence into a single scalar.

We introduce \method{}, a framework that learns VLM risk through Structured
Peer Agreement-based Risk estimation. \method{} constructs an
answer-relation graph over focal--peer and peer--peer edges, and exactly
decomposes mean focal disagreement into \emph{focal isolation} and
\emph{peer ambiguity}. It combines these relations with relative peer
confidence, aligns model-specific features using percentile ranks computed
from unlabeled examples, and maps the resulting representation to risk with a
scorer trained on source tasks.
Together, these operations preserve information suppressed by scalar
consensus while making heterogeneous confidence scales comparable. \method{}
requires only one deterministic answer and its generated-answer likelihood
from each model; it uses no hidden activations, gradients, VLM fine-tuning,
auxiliary judge, target correctness labels, or answer replacement.
\method{} reduces macro-AURC by
\GThreeRelativeReduction{} under simultaneous model-family and dataset shift, with
gains in every target setting. \Cref{fig:efficiency-bubble} further shows that
\method{} combines strong risk ordering with low inference cost,
achieving a \TaskTenCostRatio{} generation-time speedup over SCoOP at its
largest sampling budget.

Our main contributions are summarized as follows:
\begin{itemize}
  \item We show that scalar summaries of multi-VLM consensus obscure whether
  disagreement reflects focal isolation or peer ambiguity. We separate these
  cases through an exact decomposition of mean focal disagreement, then
  incorporate relative peer confidence and percentile-rank alignment across
  heterogeneous models.
  \item We introduce \method{}, an efficient fixed-focal reliability framework
  that learns selective risk from a confidence-aware representation built from
  an answer-relation graph, requiring one response per model and leaving the
  deployed answer unchanged.
  \item We validate \method{} across model families, datasets, and inference
  budgets, including simultaneous model-family and dataset shift and focal
  VLMs spanning 4B--90B parameters. Controlled comparisons isolate the value
  of structured relations, while deployment analyses demonstrate robustness
  across rank references and peer budgets.
\end{itemize}

\section{Related Work}
\label{sec:iclr-related}

\paragraph{Selective prediction and VLM failure detection.}
Selective prediction equips a predictor with a reject option and evaluates
confidence through the trade-off between the error rate on accepted answers
and the fraction of answers accepted
\citep{geifman2017selective}. In VQA, learned selectors estimate answer
reliability from the deployed model or from peer predictions available during
training \citep{whitehead2022reliable,dancette2023peers}. Other methods use
variational selective learning or retrieval-based memory to estimate answer
reliability
\citep{wieczorek2026variationalvqa,sarkar2026mapapsp}. A complementary line of
VLM failure detectors draws on black-box consistency
\citep{khan2024consistency}, learned
vision--text representations or embedding geometry
\citep{lafon2025vilu,dong2025trustvlm}, Bayesian posteriors
\citep{baumann2026bayesvlm}, or internal evidence and attention
\citep{kogilathota2026halp,huang2026euq,hoang2026pas}.
These methods require different forms of model access, including repeated
queries, learned embeddings, and model-internal states. By contrast, \method{}
estimates the risk of a fixed focal answer using only the outputs and
generated-answer likelihoods of frozen heterogeneous VLMs.

\paragraph{Sampling-based and structured semantic uncertainty.}
Black-box uncertainty commonly measures consistency across repeated responses
\citep{manakul2023selfcheckgpt,lin2024generatingconfidence}. Semantic Entropy
groups meaning-equivalent generations
\citep{kuhn2023semantic,farquhar2024semanticentropy}, while Kernel Language
Entropy, Semantic Graph Density, and SeSE preserve graded pairwise or
hierarchical relations
\citep{nikitin2024kle,li2025semanticgraphdensity,zhao2026sese}. Recent analyses
further distinguish semantic divergence from logical conflict and ambiguity
from missing knowledge
\citep{shi2026inconsistency,nan2025uncertaintysources}. \method{} similarly
preserves relations among responses rather than reducing them to a single
consistency score. Instead of comparing repeated generations from one model,
it uses one deterministic answer from each heterogeneous VLM and anchors the
graph on the focal answer whose risk is being estimated.

\paragraph{Multi-VLM consensus and structured relations.}
CrossCheckGPT uses agreement between outputs from different models for
reference-free hallucination ranking \citep{sun2024crosscheck}; Consensus
Entropy and SCoOP use multi-VLM agreement for verification, selection, or
measuring uncertainty across models
\citep{zhang2026consensus,yu2026scoop}. Multi-agent systems further exploit
structured uncertainty or model diversity to route inputs between models and
combine their predictions
\citep{zhang2026agora,tekin2026v3fusion}. These objectives range from ranking
an existing output to constructing a new system answer. In contrast, \method{}
operates in the fixed-focal setting: each peer contributes one deterministic
output solely to refine the risk ordering of an unchanged focal answer. Its
confidence-aware representation built from the answer-relation graph,
together with percentile-rank alignment, allows a scorer trained on source
model--dataset pairs to be applied to new model families and datasets without
refitting.

\section{Method}
\label{sec:iclr-method}

\begin{figure}[t]
  \centering
  \includegraphics[
    width=\textwidth,
    trim=120bp 0bp 100bp 28bp,
    clip
  ]{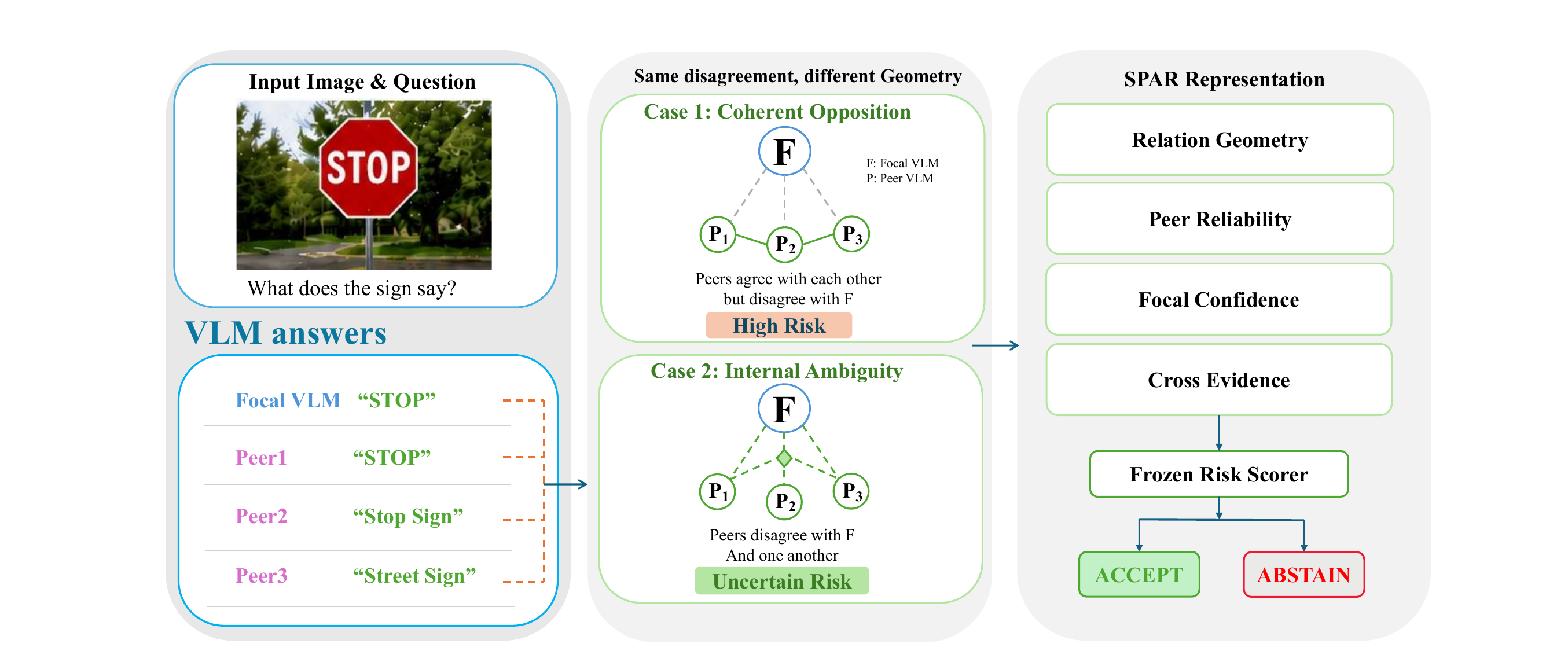}
  \par\vspace{0.2em}
  \begin{minipage}[t]{0.32\textwidth}
    \centering\textbf{(a) Fixed Predictions from\\Heterogeneous VLMs}
  \end{minipage}\hfill
  \begin{minipage}[t]{0.32\textwidth}
    \centering\textbf{(b) Structured Relations}
  \end{minipage}\hfill
  \begin{minipage}[t]{0.32\textwidth}
    \centering\textbf{(c) Selective Risk Prediction}
  \end{minipage}
  \caption{\textbf{Overview of \method{}.}
  Given a fixed focal prediction and heterogeneous peer predictions, \method{}
  constructs answer relations and exactly decomposes mean focal--peer
  disagreement \(D\) into focal isolation \(I\) and peer ambiguity \(A\). Its
  rank-aligned representation comprises focal confidence,
  answer-relation geometry, peer-reliability proxies, and cross-evidence
  interactions. A source-trained scorer maps this representation to selective
  risk and remains frozen during evaluation, without changing the focal
  answer.}
  \label{fig:iclr-method}
\end{figure}

\subsection{Fixed-Focal Selective Prediction}

\revised{For an input \(x_i=(v_i,q_i)\), the focal VLM \(M_0\) produces
the fixed answer \(a_i^0\) under evaluation, and \(K\) heterogeneous peer VLMs
\(M_1,\ldots,M_K\) produce answers \(a_i^1,\ldots,a_i^K\).} \method{} assigns
the focal answer a risk score \(\hat{s}_i\): the answer is accepted below a
chosen threshold, and the system abstains otherwise, but its content never
changes. A scorer trained on source domains is frozen for all target
model--dataset domains.

As illustrated in \cref{fig:iclr-method}, each frozen VLM is queried once and
provides only its answer and likelihood. \method{} neither aggregates peer
outputs into a new answer nor requires hidden activations, gradients, model
updates, an auxiliary judge, or target-side coefficient fitting. This interface
separates reliability estimation from focal-answer generation.

We compute focal--peer and peer--peer similarities from the answers and
combine them with confidence signals derived from token-level likelihoods to
construct the representation described below.

\subsection{Answer-Relation Decomposition}

\method{} forms a complete weighted graph \(\mathcal{G}_i=(V_i,E_i)\) with
one vertex for the focal answer and one for each peer answer. We compare each pair of answers using token-level F1,
following the standard overlap metric used in extractive QA
\citep{rajpurkar2016squad}. The resulting score
\(s(a,b)\in[0,1]\) serves as the edge weight. For \(K\geq2\), we summarize the graph by the mean
focal--peer similarity \(\bar{s}_{f,i}\) and mean peer--peer similarity
\(\bar{s}_{p,i}\):
\begin{align}
 \bar{s}_{f,i}
 &=\frac{1}{K}\sum_{k=1}^{K}s(a_i^0,a_i^k), &
 \bar{s}_{p,i}
 &=\frac{2}{K(K-1)}
   \sum_{1\leq k<\ell\leq K}s(a_i^k,a_i^\ell).
 \label{eq:iclr-graph-relations}
\end{align}
We define \(D_i\) as mean focal disagreement and \(A_i\) as peer ambiguity,
which measures disagreement among peers. Focal isolation \(I_i\) compares
agreement among peers with their agreement with the focal answer. These
quantities satisfy:
\begin{equation}
 D_i=1-\bar{s}_{f,i},\qquad
 A_i=1-\bar{s}_{p,i},\qquad
 I_i=D_i-A_i=\bar{s}_{p,i}-\bar{s}_{f,i}.
 \label{eq:iclr-decomposition}
\end{equation}

Peer ambiguity \(A_i\) increases as mean peer--peer similarity decreases, while
focal isolation \(I_i\) measures the excess of peer--peer similarity over
focal--peer similarity. At fixed \(D_i\), low \(A_i\) and high \(I_i\)
characterize coherent peer opposition, whereas high \(A_i\) and low \(I_i\)
characterize internal peer disagreement. Beyond these quantities,
\method{} further includes summary statistics of focal--peer and peer--peer
similarities, exact-match support and opposition, peer centrality, and four
focal-relative answer patterns: unanimous support, unanimous opposition,
partial support, and fragmented opposition. Complete definitions appear in
\cref{sec:iclr-feature-groups}.

\subsection{Rank-Aligned Relations}

For the answer generated by \(M_k\), let \(\ell_{it}^{k}\) be the conditional
log-probability of its \(t\)-th generated answer token, and let \(T_i^k\) be
the answer length in tokens. We convert the average token log-probability into
an answer-level likelihood risk, with larger values indicating lower
likelihood:
\begin{equation}
 u_i^k=
 1-\exp\!\left(
   \frac{1}{T_i^k}\sum_{t=1}^{T_i^k}\ell_{it}^{k}
 \right).
 \label{eq:iclr-absolute}
\end{equation}

Likelihood-derived risks and graph-level features can have different scales
across models and datasets. We therefore map each feature value to its
percentile rank across examples. For a feature \(z\), such as the
model-specific risk \(u^k\) or a graph-level quantity \(D\), \(I\), or \(A\),
observed over an unlabeled reference group \(G\), we define
\begin{equation}
 R_G(z_i)=
 \frac{\operatorname{rank}_{\mathrm{avg}}
       (z_i;\{z_j:j\in G\})-\tfrac12}{|G|}.
 \label{eq:iclr-rank}
\end{equation}
The operator \(\operatorname{rank}_{\mathrm{avg}}\) assigns average ranks
to tied values. Each graph-level feature is ranked separately across all
examples in the current model--dataset setting, denoted by \(G\).
For likelihood-derived risk, we apply the same transformation separately
to each model, obtaining \(R_{G_k}(u_i^k)\), where \(G_k\) contains the
reference examples scored by \(M_k\), with \(G_0\) corresponding to the
focal model.
Because \(R_G\) is invariant to strictly increasing reparameterizations, it
provides comparable relative features across heterogeneous focal and peer
families without target labels.

For each peer \(k\geq1\), we define the rank-aligned confidence proxy
\(c_i^k=1-R_{G_k}(u_i^k)\) and per-peer focal disagreement
\(d_i^k=1-s(a_i^0,a_i^k)\). Their confidence-weighted average is
\begin{equation}
 D_{w,i}=
\frac{\sum_{k=1}^{K}c_i^k d_i^k}{\sum_{k=1}^{K}c_i^k}.
\label{eq:iclr-weighted-disagreement}
\end{equation}

Using the pairwise answer similarities and likelihood-derived risks defined
above, \method{} constructs three groups of base features.
The focal-confidence component
\(\phi_i^{\mathrm{focal}}=R_{G_0}(u_i^0)\) captures the focal answer's
relative likelihood risk. The answer-relation group
\(\phi_i^{\mathrm{relation}}\) summarizes focal isolation, peer ambiguity,
and mean focal disagreement, together with similarity statistics,
support and opposition, peer centrality, and focal-relative answer patterns.
The peer-reliability group \(\phi_i^{\mathrm{peer}}\) summarizes peer risks
and confidence-conditioned relations, including \(D_{w,i}\).
Continuous base features are rank-aligned, while answer-pattern indicators
remain binary.

The cross-evidence group \(\phi_i^{\mathrm{cross}}\) is then formed from
products of selected aligned features, combining focal risk, answer relations,
peer confidence, and peer consistency. Representative interactions are
\(R_{G_0}(u_i^0)R_G(I_i)\) and
\(R_G(D_{w,i})[1-R_G(A_i)]\), where \(1-R_G(A_i)\) measures peer consistency.
The four groups are concatenated as
\begin{equation}
 \phi_i^{\mathrm{SPAR}}=
 \left[
 \phi_i^{\mathrm{focal}};
 \phi_i^{\mathrm{relation}};
 \phi_i^{\mathrm{peer}};
 \phi_i^{\mathrm{cross}}
 \right].
 \label{eq:iclr-representation}
\end{equation}

\begin{table}[H]
\centering
\caption{Concise specification of the 50-dimensional \method{} representation.
All continuous coordinates are percentile-rank aligned; the exact coordinate
order is given in \cref{sec:iclr-feature-groups}.}
\label{tab:feature-summary}
\small
\setlength{\tabcolsep}{5pt}
\renewcommand{\arraystretch}{1.08}
\begin{tabular}{@{}p{0.20\linewidth}cp{0.68\linewidth}@{}}
\toprule
Feature block & Dim. & Definition \\
\midrule
Focal confidence & 1 &
Rank-aligned likelihood risk of the fixed focal answer,
\(R_{G_0}(u_i^0)\). \\
Answer relations & 27 &
\(D_i\), \(I_i\), and \(A_i\); focal--peer and peer--peer similarity
statistics; support, opposition, centrality, entropy, and edit-distance
statistics; and four answer-pattern indicators. \\
Peer reliability & 13 &
Peer-risk distribution and confidence-conditioned relation statistics,
including confidence-weighted disagreement \(D_{w,i}\). \\
Cross evidence & 9 &
Products coupling aligned focal risk, answer relations, peer confidence, and
peer consistency. \\
\midrule
Total & 50 & Four complementary evidence blocks used by the frozen risk scorer. \\
\bottomrule
\end{tabular}
\end{table}

\subsection{Source-Trained Risk Scoring}

We map the representation to focal risk using L1-regularized logistic
regression:
\begin{equation}
 \hat{s}_i^{\mathrm{SPAR}}=
 \sigma\!\left(\beta_0+
 \boldsymbol{\beta}^{\top}\phi_i^{\mathrm{SPAR}}\right).
 \label{eq:iclr-sparse-scorer}
\end{equation}
During training, we assign equal total weight to each model--dataset
domain. We then keep the feature construction and fitted coefficients fixed
across all evaluation settings. The structure-free \methodscalar{} method retains focal uncertainty,
mean focal--peer disagreement, and percentile-rank alignment, but removes peer--peer
geometry, reliability structure, and their interactions. Exact feature
definitions, fitting details, and the scalar score are provided in
\cref{sec:appendix-reproducibility,sec:iclr-feature-groups}.

\section{Experiments}
\label{sec:iclr-experiments}

Our experiments ask four questions: whether \method{} improves selective-risk
ordering across focal-model families and datasets; whether the source-trained
scorer transfers under simultaneous model-family and dataset shift; whether
answer relations explain the gain beyond learned edge-free controls; and
whether the gains persist across
correctness definitions and practical deployment constraints.

\subsection{Experimental Setup}
\label{sec:iclr-protocol}

\paragraph{Source development.}
We develop \method{} on \vqavtwo{} and
\aokvqa{}~\citep{goyal2017vqav2,schwenk2022aokvqa}. Gemma-3-4B,
Phi-4-Multimodal-5.6B, and InternVL3-8B rotate between focal and
peer roles~\citep{gemmateam2025gemma3,abouelenin2025phi4mini,zhu2025internvl3}.
Representation selection, mechanism analysis, and
ablations use only these source datasets.

\paragraph{Main benchmark.}
The main comparison covers MMBench~\citep{liu2024mmbench},
MMMU~\citep{yue2024mmmu}, and MMStar~\citep{chen2024mmstar}, rotating
Gemma-3, Phi-4MM, InternVL3, GLM-4.1V~\citep{glmteam2025glm41v}, and
Llama-3.2~\citep{grattafiori2024llama3} through the focal role.
Each focal VLM is paired with three peers under the fixed rotation rule in
\cref{sec:appendix-reproducibility}; the source-trained scorer and
peer-selection rule remain unchanged throughout.

\paragraph{Joint-shift transfer.}
Simultaneous model-family and dataset transfer applies the source-trained
scorer to GLM-4.1V-9B-Thinking and
Llama-3.2-11B-Vision-Instruct on the unseen
TextVQA~\citep{singh2019textvqa} and VizWiz~\citep{gurari2018vizwiz}
datasets. Gemma-3, Phi-4MM, and InternVL3 serve as the peer models. Dataset
construction, model checkpoints, and inference settings are detailed in
\cref{sec:appendix-reproducibility}.

\paragraph{Baselines.}

We use length-normalized Sequence Likelihood (SL(norm))
~\citep{malinin2021uncertainty,lin2024contextualized} as the focal-only
baseline. We additionally compare against Answer Entropy
~\citep{liu2025enhancing}, Variation Ratios~\citep{gal2017deep},
KLE~\citep{nikitin2024kle}, \(SGD_s\)~\citep{li2025semanticgraphdensity},
Majority Voting and SCoOP~\citep{yu2026scoop}, and Consensus
Entropy~\citep{zhang2026consensus}. \methodscalar{} is our structure-free
ablation, retaining the same focal outputs and peer-call budget while
compressing the peer relations into mean disagreement. Complete definitions and
implementation details are provided in
\cref{sec:appendix-reproducibility}.

All tunable baselines are selected exclusively on the source development data
under the same macro-\aurc{} objective and frozen before evaluation.
Separately, \method{} w/o Relations uses the same source data, L1-regularized
logistic learner, and model-selection protocol as \method{}, while excluding
structured relation features beyond scalar focal--peer disagreement. It retains
focal confidence, mean focal--peer disagreement, and peer-risk statistics, but
removes peer--peer geometry, focal isolation, peer ambiguity, and answer-pattern
indicators.

\paragraph{Metrics and comparison protocol.}

All methods rank the same fixed focal answers. Deterministic multi-VLM
methods share the same four model calls as \method{}, while repeated-sampling
methods are evaluated at multiple sampling budgets. Generation time
quantifies the corresponding inference cost.

The primary metric is area under the risk--coverage curve (\aurc{}), which
summarizes selective risk over all coverage levels. Macro averages weight each
family--dataset setting equally. Metric and correctness definitions are
provided in \cref{sec:appendix-evaluation-protocol}. Statistical uncertainty
is estimated with paired bootstrap resampling.

Targeted robustness checks test two aspects of robustness. First, we vary the
VQA correctness definition. Second, we test whether percentile-rank alignment depends on
statistics from the full target set by replacing the full-target rank
reference with source-only, causal-online, or fixed-buffer estimates. All
checks use the same joint-shift focal outputs; complete configurations are
reported in the appendix.

\subsection{Main Results and Efficiency}
\label{sec:iclr-results}

\begin{table}[!t]
\centering
\caption{Setting-wise fixed-focal failure ranking across three datasets.
Each model column specifies the focal VLM, whose three peers are selected as
the first three remaining models in the fixed order of Gemma-3, Phi-4MM,
InternVL3, Llama-3.2, and GLM-4.1V. \textbf{Bold} and \underline{underlined} entries indicate the best
and second-best results, respectively.}
\label{tab:main-comparison}
\fontsize{8.25}{8.60}\selectfont
\renewcommand{\arraystretch}{0.82}
\setlength{\tabcolsep}{7pt}
\begin{tabular}{@{}lccccccc@{}}
\toprule
Method & Calls & Gemma-3 & GLM-4.1V & InternVL3 & Llama-3.2 & Phi-4MM & Avg. \\
\midrule
\multicolumn{8}{c}{\textbf{MMBench}} \\
SL(norm) & 1 & 0.067 & 0.105 & 0.034 & 0.101 & 0.026 & 0.067 \\
Answer Entropy & 10 & 0.224 & 0.072 & 0.065 & 0.113 & 0.060 & 0.107 \\
Variation Ratios & 10 & 0.224 & 0.071 & 0.065 & 0.114 & 0.061 & 0.107 \\
KLE & 10 & 0.225 & 0.103 & 0.086 & 0.195 & 0.094 & 0.141 \\
SGD$_s$ & 10 & 0.224 & 0.072 & 0.066 & 0.125 & 0.061 & 0.109 \\
Majority Voting & 40 & 0.065 & 0.056 & 0.052 & 0.108 & 0.060 & 0.068 \\
SCoOP & 40 & 0.045 & 0.043 & 0.038 & 0.089 & 0.042 & 0.051 \\
Consensus Entropy & 4 & \underline{0.040} & \underline{0.034} & 0.026 & \underline{0.058} & 0.0249 & \underline{0.037} \\
\methodtabscalar{} & 4 & 0.042 & 0.038 & \underline{0.026} & 0.059 & \textbf{0.0240} & 0.038 \\
\methodtabours{} & 4 & \textbf{0.039} & \textbf{0.025} & \textbf{0.023} & \textbf{0.053} & \underline{0.0242} & \textbf{0.033} \\
\midrule
\multicolumn{8}{c}{\textbf{MMMU}} \\
SL(norm) & 1 & 0.424 & 0.462 & 0.293 & 0.525 & \underline{0.272} & 0.395 \\
Answer Entropy & 10 & 0.570 & 0.474 & 0.326 & 0.591 & 0.310 & 0.454 \\
Variation Ratios & 10 & 0.570 & 0.478 & 0.326 & 0.594 & 0.314 & 0.456 \\
KLE & 10 & 0.578 & 0.555 & 0.431 & 0.639 & 0.435 & 0.528 \\
SGD$_s$ & 10 & 0.570 & 0.504 & 0.326 & 0.613 & 0.325 & 0.468 \\
Majority Voting & 40 & 0.433 & 0.426 & 0.370 & 0.541 & 0.377 & 0.430 \\
SCoOP & 40 & 0.368 & 0.419 & 0.339 & 0.522 & 0.333 & 0.396 \\
Consensus Entropy & 4 & \underline{0.363} & \underline{0.350} & 0.297 & \underline{0.436} & 0.287 & 0.347 \\
\methodtabscalar{} & 4 & 0.363 & 0.358 & \underline{0.289} & 0.444 & 0.275 & \underline{0.346} \\
\methodtabours{} & 4 & \textbf{0.359} & \textbf{0.345} & \textbf{0.275} & \textbf{0.430} & \textbf{0.265} & \textbf{0.335} \\
\midrule
\multicolumn{8}{c}{\textbf{MMStar}} \\
SL(norm) & 1 & 0.407 & 0.442 & \textbf{0.175} & 0.503 & 0.263 & 0.358 \\
Answer Entropy & 10 & 0.517 & 0.446 & 0.256 & 0.507 & 0.327 & 0.411 \\
Variation Ratios & 10 & 0.517 & 0.445 & 0.256 & 0.508 & 0.327 & 0.411 \\
KLE & 10 & 0.519 & 0.484 & 0.298 & 0.525 & 0.361 & 0.437 \\
SGD$_s$ & 10 & 0.517 & 0.463 & 0.262 & 0.515 & 0.328 & 0.417 \\
Majority Voting & 40 & 0.407 & 0.461 & 0.316 & 0.445 & 0.335 & 0.393 \\
SCoOP & 40 & 0.350 & 0.461 & 0.286 & 0.425 & 0.299 & 0.364 \\
Consensus Entropy & 4 & \textbf{0.331} & \underline{0.366} & 0.217 & \underline{0.372} & 0.256 & \underline{0.308} \\
\methodtabscalar{} & 4 & 0.337 & 0.373 & \underline{0.199} & 0.384 & \underline{0.254} & 0.309 \\
\methodtabours{} & 4 & \underline{0.334} & \textbf{0.332} & 0.214 & \textbf{0.351} & \textbf{0.248} & \textbf{0.296} \\
\bottomrule
\end{tabular}
\end{table}

\Cref{tab:main-comparison} presents the broad fixed-focal comparison across
five VLMs and three datasets. \method{} achieves the lowest average \aurc{} on
all three datasets and leads the broad majority of individual focal-model
settings. When averaged equally over the displayed model--dataset settings,
it reduces macro-\aurc{} from \TaskElevenBestExternalMacroAURC{} for the
strongest external competitor, Consensus Entropy, to
\TaskElevenMethodMacroAURC{}, corresponding to a
\TaskElevenBestExternalGain{} reduction. The gains extend to stronger
sampling-based estimators: \method{} improves over SCoOP, KLE, and
\(SGD_s\) by \TaskElevenSCoOPGain{}, \TaskTwelveKLEGain{}, and
\TaskTwelveSGDGain{}, respectively, while using only four model calls.

On the efficiency subset (\cref{fig:efficiency-bubble,tab:efficiency-accounting}),
\method{} uses 9.96 GPU seconds per example versus 5.48 for SL(norm) and
100.31 for SCoOP at \(k=10\), a \TaskTenCostRatio{} speedup over SCoOP.
Batched CPU processing after generation takes 1.15\,ms per example
(\cref{sec:compute-cost}).

\subsection{Transfer and Generalization}
\label{sec:iclr-transfer}

\begin{table}[!htbp]
\centering
\caption{AURC under joint model-family and dataset transfer. \textbf{Bold} and \underline{underlined} entries indicate the best and second-best results, respectively.}
\label{tab:g3-full-cohort}
\small
\setlength{\tabcolsep}{6.5pt}
\begin{tabular}{@{}lccccc@{}}
\toprule
& \multicolumn{2}{c}{GLM-4.1V} & \multicolumn{2}{c}{Llama-3.2} & \\
\cmidrule(lr){2-3}\cmidrule(lr){4-5}
Method & TextVQA & VizWiz & TextVQA & VizWiz & Macro \\
\midrule
SL(norm) & 0.1917 & 0.5326 & 0.1618 & 0.4602 & 0.3366 \\
Consensus Entropy & \underline{0.1043} & \underline{0.3544} & \underline{0.1119} & 0.3229 & \underline{0.2234} \\
\midrule
\rowcolor{oursrow} \method{} (\textit{Scalar fusion}) & 0.1115 & 0.3887 & 0.1147 & \underline{0.3219} & 0.2342 \\
\rowcolor{oursrow} \methodtabours{} & \textbf{0.0940} & \textbf{0.3194} & \textbf{0.1070} & \textbf{0.3101} & \textbf{0.2076} \\
\bottomrule
\end{tabular}
\end{table}

\begin{figure}[!b]
  \centering
  \makebox[\textwidth][c]{%
    \includegraphics[width=\textwidth,trim=2bp 40bp 2bp 18bp,clip]{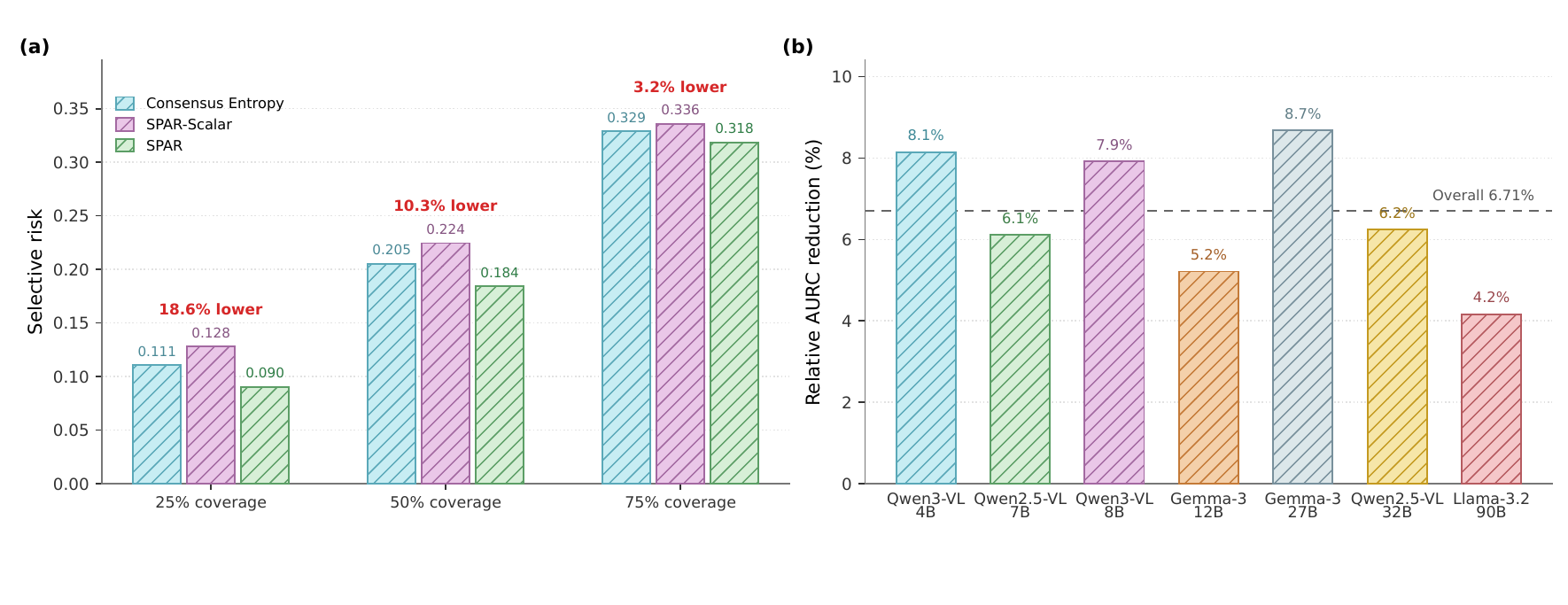}%
  }
  \caption{\textbf{Selective prediction and scale generalization.}
  \textbf{(a)} \method{} reduces selective risk at three joint-shift
  operating points. \textbf{(b)} \method{} improves AURC across seven 4B--90B
  focal VLMs; the dashed line denotes the aggregate reduction over Consensus
  Entropy.}
  \label{fig:selective-scale}
\end{figure}

Under joint shift (\cref{tab:g3-full-cohort}), \method{} improves on Consensus
Entropy in all four settings, reducing macro-\aurc{} from \GThreeBaselineMacroAURC{}
to \GThreeMethodMacroAURC{} (\GThreeRelativeReduction{}) and raising error AUROC
from \GThreeBaselineAUROC{} to \GThreeMethodAUROC{}. Selective risk falls by
18.6\%, 10.3\%, and 3.2\% at 25\%, 50\%, and 75\% coverage (\cref{fig:selective-scale}a).
When we replace all three peers with models unseen during training, the frozen
scorer outperforms Consensus Entropy on both datasets for all 12 peer combinations,
reducing average \aurc{} by 8.13\% (\cref{tab:unseen-peers}).

\begin{table}[!t]
\centering
\caption{Scale transfer across seven focal VLMs from four model families, with model sizes ranging from 4B to 90B. Entries report AURC. \textbf{Bold} and \underline{underlined} entries indicate the best and second-best results, respectively. \method{} achieves the best model-level average in every block.}
\label{tab:task13-scale-transfer}
\scriptsize
\setlength{\tabcolsep}{2.8pt}
\renewcommand{\arraystretch}{0.98}
\resizebox{\textwidth}{!}{%
\begin{tabular}{@{}llcccccc@{}}
\toprule
& & \multicolumn{6}{c}{AURC $\downarrow$} \\
\cmidrule(lr){3-8}
Focal VLM & Method & MMBench & MMMU & MMStar & TextVQA & VizWiz & Avg. \\
\midrule
Qwen3-VL-4B & SL(norm) & 0.0263 & 0.2868 & \underline{0.2162} & 0.1555 & \textbf{0.2379} & 0.1845 \\
 & Consensus Entropy & \underline{0.0200} & \underline{0.2740} & 0.2250 & \underline{0.1032} & 0.2614 & \underline{0.1767} \\
\rowcolor{oursrow}  & \methodtabours{} & \textbf{0.0189} & \textbf{0.2610} & \textbf{0.1983} & \textbf{0.0950} & \underline{0.2382} & \textbf{0.1623} \\
\midrule
Qwen2.5-VL-7B & SL(norm) & 0.0294 & 0.3318 & 0.2386 & 0.1612 & 0.2702 & 0.2062 \\
 & Consensus Entropy & \underline{0.0245} & \underline{0.3020} & \underline{0.2296} & \underline{0.1062} & \underline{0.2692} & \underline{0.1863} \\
\rowcolor{oursrow}  & \methodtabours{} & \textbf{0.0232} & \textbf{0.2865} & \textbf{0.2223} & \textbf{0.0974} & \textbf{0.2449} & \textbf{0.1749} \\
\midrule
Qwen3-VL-8B & SL(norm) & \textbf{0.0154} & \underline{0.2504} & \underline{0.1975} & 0.1580 & \textbf{0.2211} & 0.1685 \\
 & Consensus Entropy & \underline{0.0155} & 0.2553 & 0.2039 & \underline{0.0985} & 0.2473 & \underline{0.1641} \\
\rowcolor{oursrow}  & \methodtabours{} & 0.0155 & \textbf{0.2397} & \textbf{0.1820} & \textbf{0.0914} & \underline{0.2271} & \textbf{0.1511} \\
\midrule
Gemma-3-12B & SL(norm) & 0.0380 & 0.3029 & 0.3118 & 0.2088 & 0.4708 & 0.2665 \\
 & Consensus Entropy & \underline{0.0293} & \underline{0.2818} & \underline{0.2739} & \underline{0.1387} & \underline{0.3793} & \underline{0.2206} \\
\rowcolor{oursrow}  & \methodtabours{} & \textbf{0.0284} & \textbf{0.2669} & \textbf{0.2703} & \textbf{0.1329} & \textbf{0.3471} & \textbf{0.2091} \\
\midrule
Gemma-3-27B & SL(norm) & 0.0297 & 0.2695 & 0.2959 & 0.2650 & 0.5246 & 0.2769 \\
 & Consensus Entropy & \underline{0.0249} & \underline{0.2651} & \underline{0.2660} & \underline{0.1406} & \underline{0.3864} & \underline{0.2166} \\
\rowcolor{oursrow}  & \methodtabours{} & \textbf{0.0227} & \textbf{0.2436} & \textbf{0.2350} & \textbf{0.1321} & \textbf{0.3555} & \textbf{0.1978} \\
\midrule
Qwen2.5-VL-32B & SL(norm) & 0.0163 & \textbf{0.2101} & \underline{0.1994} & 0.1481 & \textbf{0.2339} & \underline{0.1616} \\
 & Consensus Entropy & \underline{0.0159} & 0.2271 & 0.2104 & \underline{0.1059} & 0.2549 & 0.1628 \\
\rowcolor{oursrow}  & \methodtabours{} & \textbf{0.0156} & \underline{0.2118} & \textbf{0.1964} & \textbf{0.0984} & \underline{0.2352} & \textbf{0.1515} \\
\midrule
Llama-3.2-90B & SL(norm) & 0.0402 & 0.3046 & 0.3018 & 0.1559 & 0.3684 & 0.2342 \\
 & Consensus Entropy & \underline{0.0293} & \underline{0.2791} & \underline{0.2766} & \underline{0.1025} & \underline{0.2844} & \underline{0.1944} \\
\rowcolor{oursrow}  & \methodtabours{} & \textbf{0.0265} & \textbf{0.2726} & \textbf{0.2581} & \textbf{0.0990} & \textbf{0.2752} & \textbf{0.1863} \\
\bottomrule
\end{tabular}
}
\end{table}

\Cref{tab:task13-scale-transfer} and \cref{fig:selective-scale}b extend this
result across
\TaskThirteenScaleFamilies{} model families and
\TaskThirteenScaleModels{} focal VLMs spanning
\TaskThirteenScaleMinimum{} to \TaskThirteenScaleMaximum{}, including the
Qwen2.5-VL, Qwen3-VL, Gemma 3, and Llama 3.2 families
\citep{bai2025qwen25vl,bai2025qwen3vl,gemmateam2025gemma3,
grattafiori2024llama3}. The frozen \method{} scorer obtains the lowest
model-level average \aurc{} for every focal VLM and reduces aggregate
\aurc{} by \TaskThirteenScaleAggregateGain{} relative to the strongest
external comparison. These results establish consistent scale generalization
across heterogeneous VLM families from 4B to 90B parameters.

\noindent\begin{minipage}{\linewidth}
We further evaluate \method{} on held-out DetailCaps
\citep{dong2024detailcaps}, a detailed image-captioning benchmark, after
fitting the risk scorer only on source captioning datasets. As shown in
\cref{tab:task26-long-answer}, \method{} achieves
the best aggregate AURC, error AUROC, and rank correlation among all
deterministic comparisons, reducing AURC from
\TaskTwentySixConsensusAURC{} for Consensus Entropy to
\TaskTwentySixSparAURC{} (\TaskTwentySixRelativeReduction{}), extending its
effectiveness to long-form captions.
\end{minipage}

\subsection{Contribution of Structured Relations}
\label{sec:iclr-relational-contribution}

\begin{table}[H]
\centering
\caption{\textbf{Relational structure and practical rank alignment under joint model-family and dataset shift.} Panel (a) shows that \method{} outperforms its w/o Relations control, which has the same candidate dimension and a closely matched active-coefficient count. Panel (b) shows that the advantage persists with full-target, source-only, causal-online, and fixed-buffer rank references. In Panel (a), bold and underlining mark the best and second-best AURC; in Panel (b), bold marks the better method in each row.}
\label{tab:task17-main-controls}
\small
\setlength{\tabcolsep}{5.0pt}
\renewcommand{\arraystretch}{1.03}
\vspace{5pt}
\begin{tabular}{@{}lccc@{}}
\toprule
\multicolumn{4}{@{}l}{\textbf{(a) Relational-structure control}} \\
Variant & Candidate coords. & Active coeff. & AURC $\downarrow$ \\
\midrule
\methodtabscalar{} & 2 & 2 & 0.2287 \\
\method{} w/o Relations & 50 & 31 & \underline{0.2217} \\
\rowcolor{oursrow} \methodtabours{} & 50 & 33 & \textbf{0.2076} \\
\midrule
\multicolumn{4}{@{}l}{\textbf{(b) Rank-reference control}} \\
Rank reference & Consensus Entropy & \method{} & Reduction (\%) $\uparrow$ \\
\midrule
Full target & 0.2234 & \textbf{0.2076} & 7.05 \\
Source-only (model-specific) & 0.2199 & \textbf{0.2049} & 6.84 \\
Causal online (128) & 0.2212 & \textbf{0.2058} & 6.99 \\
Fixed buffer (128) & 0.2235 & \textbf{0.2075} & 7.18 \\
\bottomrule
\end{tabular}
\par\vspace{-5pt}
\end{table}

The transfer gain persists under matched learner-capacity controls. As shown in
\cref{tab:task17-main-controls}A, \method{} achieves
\TaskSeventeenCapacitySparAURC{} \aurc{}, improving over the
matched w/o Relations control by \TaskSeventeenCapacityMatchedGain{} and
substantially outperforming the learned scalar control. This comparison holds
learner capacity nearly fixed: \method{} and this control both
use 50 candidate coordinates and retain 33 and 31 active coefficients,
respectively. By controlling for feature count and source supervision, this
comparison isolates the improvement brought by our method.

The matched comparison also improves error detection: \method{} raises error
AUROC from \TaskSeventeenCapacityMatchedAUROC{} to
\TaskSeventeenCapacitySparAUROC{}, a gain of
\TaskSeventeenCapacityMatchedAUROCGain{}. Paired bootstrap analysis confirms
that the AURC improvement is consistently positive. Together, these results show that
relation-aware evidence adds predictive signal beyond scalar consensus and a
w/o Relations control with the same candidate dimension and a closely matched
active-coefficient count.

\subsection{Ablation and Robustness}
\label{sec:iclr-ablation-robustness}

The leave-one-group-out results in \cref{tab:g4-feature-ablation} quantify the
four evidence groups used by \method{}. On the development evaluation,
removing any group increases macro-\aurc{}. Removing the peer-reliability group
causes the largest increase (2.52\%), followed by answer-relation geometry
(2.09\%), focal confidence (1.76\%), and cross-evidence interactions (1.43\%).
These results support the contribution of each group within the source-selected
representation.

\begin{table}[!htbp]
\centering
\caption{Component ablation of \method{} under leave-one-family-out development.}
\label{tab:g4-feature-ablation}
\small
\setlength{\tabcolsep}{5pt}
\begin{tabular*}{0.68\textwidth}{@{\extracolsep{\fill}}lrr}
\toprule
Variant & Macro-AURC$\downarrow$ & Relative increase \\
\midrule
\methodtabours{} & \textbf{0.2104} & --- \\
w/o Cross-Evidence Interactions & 0.2134 & +1.43\% \\
w/o Answer-Relation Geometry & 0.2148 & +2.09\% \\
w/o Focal Confidence & 0.2141 & +1.76\% \\
w/o Peer-Reliability Proxies & 0.2157 & +2.52\% \\
\bottomrule
\end{tabular*}
\end{table}

As shown in \cref{tab:task17-main-controls}B, \method{} retains
\TaskSeventeenDeploymentMinGain{}--\TaskSeventeenDeploymentMaxGain{} \aurc{}
reductions with source-only, causal-online, and fixed-buffer rank references,
demonstrating robust deployment without full-target statistics.

The advantage persists across four VQA correctness rules---full consensus,
consensus score \(\geq 0.6\), any nonzero consensus credit, and continuous
soft risk---with \TaskSeventeenCorrectnessMinGain{}--\TaskSeventeenCorrectnessMaxGain{}
\aurc{} reductions over Consensus Entropy
(\cref{tab:task17-correctness}).

\begin{table}[H]
\centering
\caption{\textbf{Robustness to correctness definitions.} \method{} achieves the lowest AURC under all four evaluation rules. Bold and underlined entries indicate the best and second-best results, respectively.}
\label{tab:task17-correctness}
\small
\setlength{\tabcolsep}{5.0pt}
\renewcommand{\arraystretch}{1.03}
\begin{tabular}{@{}lcccc@{}}
\toprule
Correctness definition & SL(norm) & Consensus Entropy & \method{} & Reduction vs. CE (\%) $\uparrow$ \\
\midrule
Full consensus & 0.3366 & \underline{0.2234} & \textbf{0.2076} & 7.05 \\
Consensus $\geq 0.6$ & 0.2534 & \underline{0.1508} & \textbf{0.1374} & 8.93 \\
Any consensus credit & 0.2064 & \underline{0.1196} & \textbf{0.1071} & 10.42 \\
Continuous soft risk & 0.2584 & \underline{0.1574} & \textbf{0.1437} & 8.72 \\
\bottomrule
\end{tabular}
\end{table}

In the reduced-budget tests, the three peer slots are populated cyclically from
one or two distinct peers, preserving the scorer schema while varying VLM
calls. Further controls show that \method{} improves with one, two, and three
peers, retains 4.50\%--5.73\% mean relative \aurc{} gains under 75\% joint
answer--confidence corruption, and exhibits zero representation drift under all
\GFourScaleScenarios{} monotone rescalings
(\cref{tab:g4-panel-budget,tab:g4-stress}).

Replacing token F1 with MPNet cosine or BERTScore yields similar risk
rankings (Spearman's \(\rho=0.966\) and \(0.972\), respectively). Across four uncertainty
signals, \method{} reduces \aurc{} by 26.28\%--40.11\% relative to the same
signal used alone on the focal model (\cref{sec:signal-robustness}).

\begin{table}[!htbp]
\centering
\caption{Call-budget ablation over held-out families and peer panels. Relative AURC gain is measured against the stronger of \methodtabscalar{} and Consensus Entropy; brackets summarize the range across evaluations.}
\label{tab:g4-panel-budget}
\small
\setlength{\tabcolsep}{5pt}
\begin{tabular*}{0.92\textwidth}{@{\extracolsep{\fill}}rrrrr}
\toprule
Distinct peers & Total calls & Evaluations & Mean gain & Improved \\
\midrule
1 & 2 & 12 & 3.49\% [-3.63, 8.40] & 10 \\
2 & 3 & 12 & 5.20\% [-0.07, 9.39] & 11 \\
3 & 4 & 4 & 3.20\% [0.86, 4.54] & 4 \\
\bottomrule
\end{tabular*}
\end{table}

\FloatBarrier
\section{Conclusion}
\label{sec:iclr-conclusion}

We introduced \method{}, a confidence-aware relational framework for
selective prediction with heterogeneous VLMs. By combining the decomposition of
focal disagreement into focal isolation and peer ambiguity with relative peer
confidence and percentile-rank alignment, \method{} preserves answer structure
that scalar consensus discards and converts it into a transferable risk
ordering. Extensive experiments show consistent improvements over peer-based
and repeated-sampling alternatives, including under simultaneous model-family
and dataset shift and across focal models spanning 4B to 90B parameters.
Capacity-matched controls isolate the contribution of relational evidence,
while correctness and rank-reference analyses show that the advantage persists
under practical evaluation and deployment choices. Together, these results
establish structured answer relations as an effective and transferable
reliability signal for fixed-focal selective prediction.

\subsection*{AI use statement}

Generative AI tools assisted with literature searches, analysis of experimental
results, limited language polishing, and LaTeX formatting. The research content,
experimental results, and figures were produced by the authors. The authors
reviewed all suggested edits and take full responsibility for the final
manuscript.

\FloatBarrier
\clearpage
\begingroup
\hbadness=10000
\renewcommand{\refname}{References\label{page:references-start}}
\bibliographystyle{iclr2027_conference}
\bibliography{references}
\endgroup

\appendix
\section{Appendix Overview}
\label{sec:appendix-overview}

The appendix provides reproducibility details and additional analyses.
\Cref{sec:appendix-reproducibility}
describes datasets, models, parsing, baselines, statistics, and computational
records.
\Cref{sec:appendix-additional-results} reports detailed transfer, selective,
robustness, and format-failure analyses.
\Cref{sec:iclr-feature-groups} gives the complete feature specification.
\Cref{sec:appendix-limitations} discusses limitations and future directions.

\section{Reproducibility and Experimental Details}
\label{sec:appendix-reproducibility}

\subsection{Datasets and Sample Construction}

Source development uses VQAv2 and A-OKVQA. The held-out joint family--dataset
transfer uses 5,000 TextVQA validation examples and all 4,319
available VizWiz validation examples per focal model. Family--dataset settings
are kept separate during evaluation, and macro results assign equal weight to
each setting rather than to each example. Repeated questions associated with
one image remain in the same bootstrap cluster.

\subsection{Models, Prompts, and Decoding}

Development rotates Gemma-3, Phi-4MM, and InternVL3 through the focal
role.  The primary transfer fixes these three models as peers and evaluates
GLM-4.1V and Llama-3.2 as unseen focal families. For the broad comparison,
the ordered model list is
Gemma-3, Phi-4MM, InternVL3, Llama-3.2, and GLM-4.1V; for each focal VLM, the
first three distinct models other than the focal serve as peers. Unless
otherwise specified for repeated-sampling baselines, \method{} and
deterministic peer-based comparisons use one deterministic generation per
model and example. Each model uses a fixed prompt and generation configuration
throughout evaluation.

\subsection{Answer Parsing and Correctness}

Answers are normalized with the standard VQA text normalization before
correctness and token-level F1 similarities are computed.  A focal answer is
counted as correct only when its VQA consensus score equals one.  Partial-credit,
unparsed, and generation-limit outputs are treated as failures in the primary
metric.  Parser identity and generation-limit status are retained as separate
fields so that format failures can be analyzed without reconstructing an
answer from incomplete reasoning.

\subsection{Score Construction and Scorer Fitting}

The generated-answer risk \(u_i^k\) is defined from length-normalized
likelihood in \cref{eq:iclr-absolute}. Normalized Sequence Likelihood is the
corresponding focal-only ordering.

For confidence-aware disagreement, increasing the weight of peer \(k\) changes
\cref{eq:iclr-weighted-disagreement} according to
\begin{equation}
 \frac{\partial D_{w,i}}{\partial c_i^k}
 =\frac{d_i^k-D_{w,i}}{\sum_{\ell=1}^{K}c_i^\ell},
 \label{eq:iclr-weight-derivative}
\end{equation}
so confident opposition and confident support affect the representation in
opposite directions.

The \method{} risk scorer is L1 logistic regression. Nested, grouped source
validation selects the regularization strength from a prespecified grid; the
selected final scorer uses \(C=1\), the \texttt{liblinear} solver, at most
1,000 iterations, and random seed 20260727. Each source model--dataset domain
receives equal total weight. The 50-dimensional feature order and all fitted
coefficients are fixed before target labels are accessed.

\subsection{Baselines and Hyperparameters}

Fusion weights for tunable external comparisons are selected by source-only
validation over a prespecified candidate grid.
All compared scores rank the same immutable focal outputs.
\method{} (\textit{Scalar fusion}) retains focal risk and mean focal--peer disagreement:
\begin{equation}
 \hat{s}_i^{\mathrm{scalar}}
 =R_{G_0}(u_i^0)+\alpha R_G(D_i).
 \label{eq:iclr-scalar}
\end{equation}
The learned scalar control in \cref{tab:task17-main-controls}A uses the same
two coordinates, $R_{G_0}(u_i^0)$ and $R_G(D_i)$, but learns their
coefficients with the same source-only sparse-logistic protocol as \method{}.
Consensus Entropy replaces the disagreement term with the focal answer's mean
normalized character-edit distance to the peer panel and uses the same
target-rank interface.
Restricted learned controls use the same source protocol as \method{} but
retain only their specified feature groups.

The deterministic peer-based comparison uses one focal output and the same
three peer outputs per example. No method in this comparison uses repeated
sampling, an auxiliary judge, answer replacement, or routing.
SL(norm) uses only the focal output and therefore has a
lower call budget. Systems that alter the evaluated answer or require additional
generations must be reported separately from this fixed-focal comparison.

The broad comparison in \cref{tab:main-comparison} evaluates MMBench, MMMU, and
MMStar across five focal VLMs. It includes SL(norm); Answer Entropy, Variation
Ratios, KLE, and \(SGD_s\) at \(k=10\); Majority Voting and SCoOP at \(k=10\);
normalized-edit Consensus Entropy; \methodscalar{}; and \method{}. SCoOP
preserves normalized per-model entropy, inverse-entropy weighting, linear
opinion pooling, and fused entropy; its MCQ option space is replaced with exact
clusters after standard VQA answer normalization. Majority Voting uses the same
clusters and preserves the model-level vote and local-probability tie break.

The efficiency comparison in
\cref{fig:efficiency-bubble,tab:efficiency-accounting} uses the same immutable
focal answers on 1,000 examples from each of TextVQA and VizWiz for each focal
family, selected by a prespecified hash order before target-label access. It
visualizes nine configurations: SL(norm), Answer Entropy at \(k=10\), Majority
Voting at \(k=10\), normalized-edit Consensus Entropy, SCoOP at
\(k\in\{3,5,10\}\), \methodscalar{}, and \method{}.
Answer Entropy uses 10 focal generations; SCoOP uses 12, 20, and 40 total VLM
calls at the three sampling budgets, and Majority Voting uses 40. Consensus
Entropy, \methodscalar{}, and \method{} each use one focal and three peer
generations, while SL(norm) uses only the focal generation. Every configuration
ranks the same immutable focal answers and is evaluated without answer
replacement. This comparison is reported separately from the primary
evaluation on 5,000 TextVQA and 4,319 VizWiz examples.

\subsection{Metrics and Statistical Analysis}
\label{sec:appendix-evaluation-protocol}

For \(n\) examples ordered by increasing predicted risk, let
\(\operatorname{risk}(m)\) be the error rate among the first \(m\) accepted
examples.  The primary metric is
\begin{equation}
 \operatorname{\aurc}=
 \frac{1}{n}\sum_{m=1}^{n}\operatorname{risk}(m),
 \label{eq:iclr-aurc}
\end{equation}
where lower is better.  Secondary metrics are error AUROC and risk at 25\%,
50\%, and 75\% coverage.  Score
ties are resolved by immutable sample ID.  Paired uncertainty estimates use
10,000 resamples of
image clusters within each fixed family--dataset setting, followed by an
equal-weight average across settings.

All representation choices, hyperparameters, baselines, and analysis
procedures were finalized using source data. Target correctness labels were
used only after risk scores had been produced.

\subsection{Computational Cost}
\label{sec:compute-cost}

\Cref{tab:efficiency-accounting} sums generation time across models on AMD
Instinct MI210 GPUs. Peak memory is the maximum for a single model.
Model-weighted calls account for checkpoint size.

\begin{table}[!htbp]
  \centering
  \caption{Compute accounting for the shared efficiency comparison.}
  \label{tab:efficiency-accounting}
  \small
  \setlength{\tabcolsep}{4.5pt}
  \begin{tabular}{lccccc}
    \toprule
    Method & Calls & \shortstack{Model-weighted\\calls (B)} & \shortstack{GPU s/\\example} & GPU-hours & \shortstack{Peak VRAM\\(GiB)} \\
    \midrule
    SL(norm) & 1 & 10.48 & 5.48 & 6.09 & 26.80 \\
    Answer Entropy & 10 & 104.81 & 55.73 & 61.92 & 26.80 \\
    Majority Voting & 40 & 286.70 & 100.31 & 111.46 & 26.80 \\
    SCoOP ($k=3$) & 12 & 86.01 & 30.64 & 34.05 & 26.80 \\
    SCoOP ($k=5$) & 20 & 143.35 & 50.14 & 55.71 & 26.80 \\
    SCoOP ($k=10$) & 40 & 286.70 & 100.31 & 111.46 & 26.80 \\
    Consensus Entropy & 4 & 28.67 & 9.96 & 11.07 & 26.80 \\
    \midrule
    \rowcolor{oursrow}\methodtabscalar{} & 4 & 28.67 & 9.96 & 11.07 & 26.80 \\
    \rowcolor{oursrow}\methodtabours{} & 4 & 28.67 & 9.96 & 11.07 & 26.80 \\
    \bottomrule
  \end{tabular}
\end{table}

On the 4{,}000-example efficiency subset, \method{} achieves
\TaskTenMethodMacroAURC{} macro-\aurc{}, compared with
\TaskTenBestBaselineMacroAURC{} for Consensus Entropy using the same four
generations, 0.3297 for SL(norm) and \TaskTenSCoOPMacroAURC{} for SCoOP at \(k=10\).
Separately, we timed rank alignment, relation and interaction features, and
scoring on CPU. The median over five passes through 18{,}638 joint-shift
examples was 1.15\,ms per example, excluding network and orchestration costs.

\section{Additional Experimental Results}
\label{sec:appendix-additional-results}

\subsection{Long-Form Captioning Transfer}
\label{sec:appendix-long-answer}

We additionally test whether the relation-aware risk architecture extends
beyond short-form VQA. The same risk scorer is fitted on TextCaps, NoCaps, and
IIW-400 source captioning data
\citep{sidorov2020textcaps,agrawal2019nocaps,garg2024imageinwords}, then frozen
before evaluation on a held-out split of DetailCaps
\citep{dong2024detailcaps}. Gemma-3-4B, Phi-4-Multimodal-5.6B, InternVL3-8B,
and Idefics2-8B rotate through the focal role, with the other three models
serving as peers
\citep{gemmateam2025gemma3,abouelenin2025phi4mini,zhu2025internvl3,laurencon2024idefics2}.
Each method ranks the same detailed focal captions. Within each focal-model
setting, caption quality is the mean of empirical CIDEr and ROUGE-L
percentiles, and continuous risk is one minus this quality. AURC averages
continuous risk over accepted prefixes, error AUROC treats the lowest-quality
quartile as failure, and Spearman's \(\rho\) correlates predicted risk with
continuous risk. UNCERTAINTY-LINE corrects focal likelihood for output-length
effects \citep{vashurin2025uncertaintyline}. The semantic estimators use one
deterministic answer from each VLM, matching \method{}'s four-call interface.

\begin{table}[!htbp]
  \centering
  \caption{\textbf{Long-form captioning transfer on DetailCaps.} Results are averaged across four focal VLMs. Bold and underlined entries indicate the best and second-best results, respectively.}
  \label{tab:task26-long-answer}
  \small
  \setlength{\tabcolsep}{8pt}
  \begin{tabular}{lccc}
    \toprule
    Method & AURC $\downarrow$ & Error AUROC $\uparrow$ & Spearman $\rho$ $\uparrow$ \\
    \midrule
    SL(norm) & 0.465 & 0.582 & 0.173 \\
    UNCERTAINTY-LINE & 0.471 & 0.577 & 0.151 \\
    Semantic Entropy & 0.503 & 0.493 & -0.018 \\
    KLE & 0.499 & 0.508 & 0.007 \\
    $SGD_s$ & 0.499 & 0.507 & 0.008 \\
    Consensus Entropy & \underline{0.435} & \underline{0.644} & \underline{0.285} \\
    \rowcolor{oursrow}    \methodtabours{} & \textbf{0.428} & \textbf{0.672} & \textbf{0.333} \\
    \bottomrule
  \end{tabular}
\end{table}

As shown in \cref{tab:task26-long-answer}, \method{} achieves the best
aggregate result on all three metrics. It reduces AURC by
\TaskTwentySixRelativeReduction{} relative to Consensus Entropy, with a paired
95\% interval of [\TaskTwentySixBootstrapLow{},
\TaskTwentySixBootstrapHigh{}], and improves upon that strongest deterministic
comparison for \TaskTwentySixFocalWins{} of the \TaskTwentySixFocalCells{}
focal VLMs. This complementary result demonstrates that \method{}'s relational
evidence remains effective after source-caption fitting and transfer to an
unseen long-form captioning domain.

\subsection{Statistical Significance and Source-Resampling Stability}
\label{sec:appendix-seed-stability}

We examine uncertainty from finite evaluation samples and variation induced by
source-data resampling.

\paragraph{Paired statistical significance.}
Holding the fixed source-trained scorer constant, we resample evaluation image
clusters within each model--dataset setting. As shown in
\cref{tab:statistical-significance}, the paired 95\% intervals remain above
zero on joint family--dataset transfer, the broad MCQ comparison, and
scale transfer, establishing significant AURC reductions across all
three evaluation regimes.

\paragraph{Source-resampling stability.}
We separately refit the risk scorer using five independently seeded,
dataset-stratified source image-cluster resamples while keeping the VLM
predictions, percentile-rank alignment, and evaluation data fixed. The
72B--90B evaluation uses a fixed peer panel of Gemma-3-4B,
Phi-4-Multimodal-5.6B, and InternVL3-8B. The refit
columns of \cref{tab:statistical-significance} summarize the resulting
variation. Every refit improves over Consensus Entropy across the reported
evaluation scopes, supporting stability under source-data resampling.

\begin{table}[!htbp]
\centering
\caption{Statistical significance and source-resampling stability of \method{}
relative to Consensus Entropy. Fixed-scorer columns report relative AURC
reductions and paired bootstrap confidence intervals. Refit columns summarize
five source-data resamples as mean $\pm$ standard deviation. Dashes indicate
unreported fixed-scorer statistics. The 72B--90B scope covers
Qwen2.5-VL-72B-Instruct, InternVL3-78B, and Llama-3.2-90B-Vision-Instruct on
MMBench, MMMU, MMStar, TextVQA, and VizWiz (15 model--dataset settings).
The ScienceQA-IMG and POPE scope covers Gemma-3-4B, GLM-4.1V-9B-Thinking,
InternVL3-8B, Llama-3.2-11B-Vision-Instruct, and Phi-4-Multimodal-5.6B
(10 settings).}
\label{tab:statistical-significance}
\label{tab:seed-stability}
\small
\setlength{\tabcolsep}{4.0pt}
\renewcommand{\arraystretch}{1.05}
\resizebox{\textwidth}{!}{%
\begin{tabular}{@{}lcccc@{}}
\toprule
& \multicolumn{2}{c}{Fixed scorer} & \multicolumn{2}{c}{Source-data refits} \\
\cmidrule(lr){2-3}\cmidrule(lr){4-5}
Evaluation scope & Reduction (\%) $\uparrow$ & Paired 95\% CI (\%) & AURC $\downarrow$ & Reduction (\%) $\uparrow$ \\
\midrule
Joint family--dataset transfer & 7.05 & [6.19, 7.89] & 0.2094 $\pm$ 0.0014 & 6.27 $\pm$ 0.64 \\
Broad MCQ comparison & 4.06 & [3.12, 4.96] & 0.2214 $\pm$ 0.0013 & 3.93 $\pm$ 0.56 \\
Scale transfer (35 settings) & 6.71 & [6.15, 7.23] & 0.1772 $\pm$ 0.0010 & 6.14 $\pm$ 0.52 \\
72B--90B focal VLMs & -- & -- & 0.1527 $\pm$ 0.0011 & 4.96 $\pm$ 0.68 \\
ScienceQA-IMG and POPE transfer & -- & -- & 0.0562 $\pm$ 0.0005 & 2.63 $\pm$ 0.81 \\
\bottomrule
\end{tabular}
}
\end{table}

\subsection{Controlled Analyses under Joint Transfer}

\paragraph{Learned capacity controls.}
\Cref{tab:task17-capacity-full} compares \method{} with learned scalar,
dimension-matched, nonlinear edge-free, and w/o Relations controls. The w/o
Relations model uses the same source-training and model-selection protocol
and 50-coordinate candidate dimension, selecting 31 active coefficients,
compared with 33 for \method{}. Joint-transfer \aurc{} falls from
\TaskSeventeenCapacityMatchedAURC{} to \TaskSeventeenCapacitySparAURC{},
a relative reduction of \TaskSeventeenCapacityMatchedGain{}, while error
AUROC rises from \TaskSeventeenCapacityMatchedAUROC{} to
\TaskSeventeenCapacitySparAUROC{}. The paired AURC gain has a 95\% interval
of [\TaskSeventeenCapacityBootstrapLow{},
\TaskSeventeenCapacityBootstrapHigh{}], showing that the transfer advantage
is not explained by feature count, coefficient count, or source supervision
alone.

\begin{table}[!htbp]
\centering
\caption{Learned controls for feature dimension, active-coefficient count, and learner capacity. Bold and underlining mark the best and second-best AURC.}
\label{tab:task17-capacity-full}
\small
\setlength{\tabcolsep}{4.0pt}
\renewcommand{\arraystretch}{1.03}
\begin{tabular}{@{}lccc@{}}
\toprule
Variant & Candidate coords. & Active coeff. & Joint-transfer AURC $\downarrow$ \\
\midrule
Learned scalar & 2 & 2 & 0.2287 \\
Edge-free linear & 17 & 9 & \underline{0.2148} \\
Edge-free (dimension-matched) & 50 & 13 & 0.2219 \\
\method{} w/o Relations & 50 & 31 & 0.2217 \\
Edge-free nonlinear & 17 & -- & 0.2162 \\
\methodtabours{} & 50 & 33 & \textbf{0.2076} \\
\bottomrule
\end{tabular}
\end{table}

\begin{figure}[!htbp]
  \centering
  \makebox[\textwidth][l]{%
    \includegraphics[width=\textwidth]{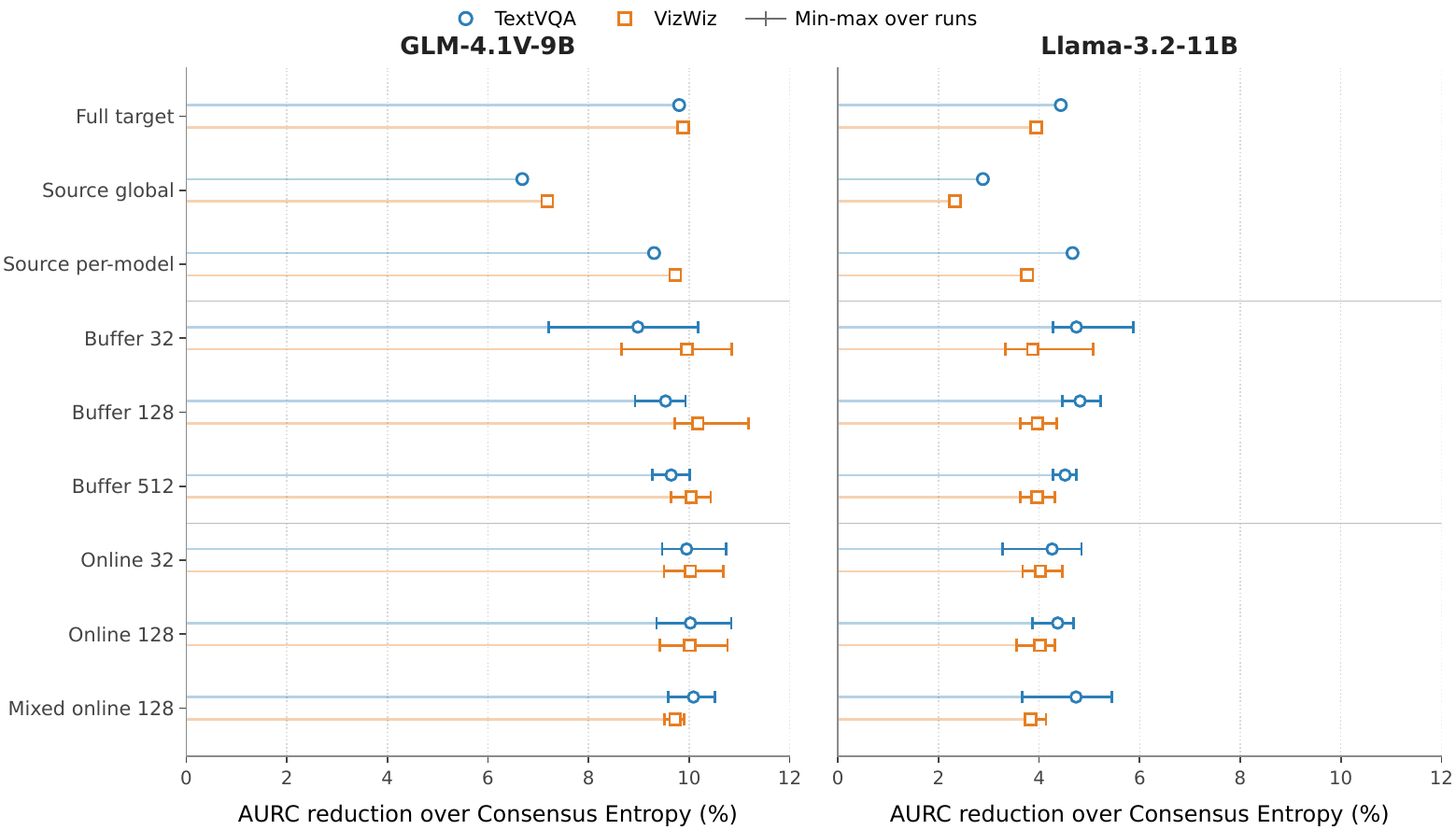}%
  }
  \caption{\textbf{Robustness to rank-reference estimation under joint
  transfer.} Relative AURC reductions of \method{} over Consensus Entropy
  across nine rank-reference schemes. Markers show deterministic estimates or
  means; error bars span five sampled buffers or 20 input orders. Positive
  reductions across both focal VLMs and target datasets demonstrate robustness
  to source-only, finite-buffer, and online rank references.}
  \label{fig:rank-reference-robustness}
\end{figure}

\paragraph{Target rank references.}
\Cref{fig:rank-reference-robustness} compares nine full-target, source-only,
finite-buffer, and online rank references across the joint-transfer settings.
All 36 reductions over Consensus Entropy remain positive, including the ranges
induced by buffer sampling and input order. Together with the representative
AURC values in \cref{tab:task17-main-controls}B, this result shows that
\method{} retains its advantage without access to the complete target-unlabeled
distribution.

\FloatBarrier

\subsection{Peer and Scale Stress Tests}

\Cref{tab:g4-stress} reports peer duplication, 75\% joint corruption, and
monotone-rescaling analyses.

\begin{table}[!htbp]
\centering
\caption{Robustness to peer perturbations and monotone rescaling. Joint corruption simultaneously perturbs answers and confidence on 75\% of examples; brackets span four held-out families and three seeds. Strictly increasing transforms leave empirical-rank features unchanged.}
\label{tab:g4-stress}
\small
\setlength{\tabcolsep}{6pt}
\begin{tabular*}{\textwidth}{@{\extracolsep{\fill}}lll}
\toprule
Perturbation & Reported quantity & Result \\
\midrule
Duplicate highest-confidence peer & Relative AURC gain & +4.29\% \\
Duplicate lowest-confidence peer & Relative AURC gain & +5.22\% \\
Corrupt one peer on 75\% of examples & Mean relative AURC gain & +4.50\% [+2.15, +8.23] \\
Corrupt two peers on 75\% of examples & Mean relative AURC gain & +5.73\% [+1.60, +10.90] \\
Strictly increasing scale transforms & Maximum rank-feature drift & 0.0 (16 scenarios) \\
\bottomrule
\end{tabular*}
\end{table}

\subsection{Format-Failure Sensitivity}

\Cref{tab:g3-format-sensitivity} tests whether parser or generation-limit
failures explain the primary advantage. The reduction over Consensus Entropy
persists within both focal families after excluding the relevant failure
strata under equal-dataset macro aggregation.

\begin{table}[H]
  \centering
  \small
  \setlength{\tabcolsep}{4.5pt}
  \caption{Format-failure sensitivity under joint model-family and
  dataset transfer. AURC is averaged equally across TextVQA and VizWiz.}
  \label{tab:g3-format-sensitivity}
  \begin{tabular}{llrrrr}
    \toprule
    Focal & Retained stratum & \(n\) & \method{} & CE & Reduction \\
    \midrule
    GLM-4.1V & All outputs & 9,319 & 0.2067 & 0.2293 & 9.87\% \\
    GLM-4.1V & Successfully parsed & 8,979 & 0.1972 & 0.2211 & 10.78\% \\
    GLM-4.1V & No generation-limit hit & 9,027 & 0.1988 & 0.2224 & 10.60\% \\
    Llama-3.2 & All outputs & 9,319 & 0.2086 & 0.2174 & 4.07\% \\
    Llama-3.2 & No generation-limit hit & 9,276 & 0.2071 & 0.2160 & 4.12\% \\
    \bottomrule
  \end{tabular}
\end{table}

\FloatBarrier

\subsection{Transfer to Unseen Peer Models}
\label{sec:peer-transfer}

We keep the focal answers, examples, and learned coefficients from
\cref{tab:g3-full-cohort} fixed. For each new group of three peers (a panel),
we recompute percentile ranks using unlabeled outputs within each focal
model and dataset. Both methods use the same four model outputs per example.

\paragraph{Replacing all three peers.}
Each panel includes one Qwen3-VL model (4B or 8B) and one Qwen2.5-VL model
(7B or 32B). For GLM-4.1V, the third peer is Llama-3.2-Vision (11B or 90B),
giving eight panels. For Llama-3.2-11B, the third peer is GLM-4.1V-9B,
giving four. None of these peers participated in scorer training.
We average panels within each focal model and dataset, then weight the two
datasets and the two focal models equally.

\begin{table}[H]
\centering
\caption{Transfer to 12 unseen peer panels. Each panel is evaluated on both
datasets. Overall results weight the two focal models equally.}
\label{tab:unseen-peers}
\small
\setlength{\tabcolsep}{6pt}
\begin{tabular*}{\linewidth}{@{\extracolsep{\fill}}llccc@{}}
\toprule
Focal model & Method & TextVQA \(\downarrow\) & VizWiz \(\downarrow\) & Avg. \aurc{} \(\downarrow\) \\
\midrule
GLM-4.1V (8 panels) & Consensus Entropy & 0.1067 & 0.3140 & 0.2103 \\
 & \method{} & \textbf{0.0893} & \textbf{0.2771} & \textbf{0.1832} \\
\midrule
Llama-3.2 (4 panels) & Consensus Entropy & 0.1092 & 0.2946 & 0.2019 \\
 & \method{} & \textbf{0.1038} & \textbf{0.2872} & \textbf{0.1955} \\
\midrule
Overall (12 panels) & Consensus Entropy & 0.1079 & 0.3043 & 0.2061 \\
 & \method{} & \textbf{0.0966} & \textbf{0.2822} & \textbf{0.1894} \\
\bottomrule
\end{tabular*}
\end{table}

\method{} achieves lower \aurc{} than Consensus Entropy in all 24
panel--dataset comparisons (\cref{tab:unseen-peers}). The reduction is
larger for GLM-4.1V (12.89\%) than for Llama-3.2 (3.16\%). The overall
reduction is 8.13\% (95\% CI [7.25\%, 9.01\%]). For both peer experiments,
we use the paired image-cluster bootstrap in
\cref{sec:appendix-evaluation-protocol}, sharing each draw across panels
within a focal model and dataset. The intervals quantify sampling uncertainty
for the tested panels.

\paragraph{Progressive replacement.}
We next fix one replacement triplet per focal model. Both triplets use
Qwen3-VL-4B and Qwen2.5-VL-7B, with Llama-3.2-Vision-11B for GLM-4.1V
and GLM-4.1V-9B for Llama-3.2. To replace \(r\) peers we choose \(3-r\)
original peers and \(r\) replacements in all possible ways. This gives
1, 9, 9, and 1 panels per focal model for \(r=0,1,2,3\).
The reduction over Consensus Entropy remains positive at every step
(\cref{tab:progressive-peers}). The last row uses only the two fixed
triplets from the larger set in \cref{tab:unseen-peers}.

\begin{table}[H]
\centering
\caption{Progressive peer replacement. Reductions compare \method{} with
Consensus Entropy (CE) on the same panels. The first row repeats the original
joint-transfer result and its interval from \cref{tab:statistical-significance}.}
\label{tab:progressive-peers}
\small
\setlength{\tabcolsep}{3pt}
\begin{tabular*}{\linewidth}{@{\extracolsep{\fill}}cccccccl@{}}
\toprule
 &
\multicolumn{2}{c}{TextVQA \(\downarrow\)} &
\multicolumn{2}{c}{VizWiz \(\downarrow\)} &
\multicolumn{2}{c}{Avg. \aurc{} \(\downarrow\)} &
Reduction (\%) \\
\cmidrule(lr){2-3}\cmidrule(lr){4-5}\cmidrule(lr){6-7}
New peers & CE & \method{} & CE & \method{} & CE & \method{} & [95\% CI] \\
\midrule
0 & 0.1081 & \textbf{0.1005} & 0.3386 & \textbf{0.3148} & 0.2234 & \textbf{0.2076} & 7.05 [6.19, 7.89] \\
1 & 0.1076 & \textbf{0.0983} & 0.3256 & \textbf{0.3018} & 0.2166 & \textbf{0.2000} & 7.65 [6.94, 8.38] \\
2 & 0.1076 & \textbf{0.0966} & 0.3142 & \textbf{0.2912} & 0.2109 & \textbf{0.1939} & 8.07 [7.33, 8.83] \\
3 & 0.1075 & \textbf{0.0952} & 0.3040 & \textbf{0.2831} & 0.2058 & \textbf{0.1892} & 8.06 [7.04, 9.10] \\
\bottomrule
\end{tabular*}
\end{table}

\subsection{Sensitivity to Similarity and Uncertainty Measures}
\label{sec:signal-robustness}

We vary one input to \method{} at a time on the four joint-shift settings
in \cref{tab:g3-full-cohort}. All variants evaluate the same 18{,}638 fixed
focal answers. We fit each alternative scorer on source data and freeze it
before evaluation.

\paragraph{Answer similarity.}
We replace token F1 on all six answer pairs and recompute every feature
that depends on it. Exact-match indicators and edit distances remain fixed.
We use cosine similarity between \texttt{all-mpnet-base-v2} answer
embeddings~\citep{song2020mpnet} or BERTScore F1~\citep{zhang2020bertscore}
averaged over both answer orders (RoBERTa-large, layer 17, no IDF weighting
or baseline rescaling). We clip both similarities to \([0,1]\).

\begin{table}[H]
\centering
\caption{Changes in macro-\aurc{} relative to token F1, with all three scorers
refitted under the same protocol. Spearman correlations compare each
quantity to its token-F1 counterpart and are averaged across the four settings.}
\label{tab:similarity-measures}
\small
\setlength{\tabcolsep}{3pt}
\begin{tabular*}{\linewidth}{@{\extracolsep{\fill}}lccccc@{}}
\toprule
 & & & \multicolumn{3}{c}{Spearman's \(\rho\)} \\
\cmidrule(lr){4-6}
Similarity & \(\Delta\)\aurc{} \(\downarrow\) & Paired 95\% CI & Isolation & Ambiguity & Risk score \\
\midrule
Token F1 & Reference & --- & 1.000 & 1.000 & 1.000 \\
MPNet cosine & \(+0.0022\) & \([+0.0011,+0.0032]\) & 0.846 & 0.875 & 0.966 \\
BERTScore & \(+0.0006\) & \([-0.0003,+0.0015]\) & 0.474 & 0.495 & 0.972 \\
\bottomrule
\end{tabular*}
\end{table}

The choice of similarity affects the interpretation of individual relations.
For example, BERTScore changes the rankings of focal isolation and peer
ambiguity substantially, yet its final risk scores correlate strongly with
those from token F1 (\cref{tab:similarity-measures}). The paired interval
for BERTScore includes zero, while MPNet cosine slightly increases \aurc{}.
Token F1 requires no additional encoder.

\paragraph{Per-model uncertainty.}
We replace likelihood risk for the focal model and all three peers while
keeping their deterministic answers and answer relations fixed. Mean token
entropy averages next-token entropy along the answer~\citep{malinin2021uncertainty}.
Top-two margin risk is one minus the mean probability gap between the two
most likely tokens at each answer position~\citep{wang2024cotdecoding}.
Variation ratio is one minus the frequency of the most common normalized
answer among ten additional samples per model (temperature 1, top-\(p\)
0.9, top-\(k\) 50). These samples serve only to estimate uncertainty.

\begin{table}[H]
\centering
\caption{Macro-\aurc{} for each uncertainty signal used alone on the focal
model and within \method{} on all four models. Each reduction is relative to
the focal-only score in the same row.}
\label{tab:uncertainty-signals}
\small
\setlength{\tabcolsep}{4pt}
\begin{tabular*}{\linewidth}{@{\extracolsep{\fill}}lccc@{}}
\toprule
Uncertainty signal & Focal only \(\downarrow\) & \method{} with this signal \(\downarrow\) & Reduction \(\uparrow\) \\
\midrule
Likelihood (SL(norm)) & 0.3366 & \textbf{0.2076} & 38.31\% \\
Mean token entropy & 0.3341 & \textbf{0.2097} & 37.24\% \\
Top-two margin risk & 0.3433 & \textbf{0.2056} & 40.11\% \\
Variation ratio (10 samples) & 0.2741 & \textbf{0.2021} & 26.28\% \\
\bottomrule
\end{tabular*}
\end{table}

For each signal, \method{} improves on ranking by focal uncertainty alone
(\cref{tab:uncertainty-signals}). Within \method{}, the top-two margin
improves on likelihood without additional generations when the two leading
token probabilities are available. Variation ratio yields the lowest
\aurc{} at the cost of repeated sampling.

\section{Feature Specification}
\label{sec:iclr-feature-groups}

The \method{} representation is constructed from pairwise answer relations and
likelihood-derived model-risk coordinates. Its four evidence groups correspond
to the construction in \cref{eq:iclr-representation}. This section specifies
their fixed coordinate order. For compactness,
\(\operatorname{stat}_{\mathrm{mean,min,max,sd}}(\cdot)\) returns the listed
population statistics in that order; analogous notation is used below for
other ordered statistics.

\paragraph{Primitive answer relations.}
For normalized answers \(a\) and \(b\), let \(n_a(w)\) and \(n_b(w)\) denote
the multiplicities of token \(w\), and let \(N_a=\sum_w n_a(w)\) and
\(N_b=\sum_w n_b(w)\). Their token-count overlap is
\begin{equation}
 o(a,b)=\sum_w\min\{n_a(w),n_b(w)\},
 \qquad
 s(a,b)=
 \begin{cases}
 \dfrac{2o(a,b)}{N_a+N_b}, & N_a+N_b>0,\\[3pt]
 0, & N_a+N_b=0.
 \end{cases}
 \label{eq:feature-token-f1}
\end{equation}
This is equivalent to the harmonic mean of token precision
\(o(a,b)/N_a\) and recall \(o(a,b)/N_b\) whenever the corresponding
denominators are nonzero.

Write
\(s_k=s(a_i^0,a_i^k)\), \(p_{k\ell}=s(a_i^k,a_i^\ell)\), and
\(d_k=1-s_k\). The mean focal disagreement \(D_i\), focal isolation \(I_i\),
and peer ambiguity \(A_i\) are defined in \cref{eq:iclr-decomposition}. Let
\(\tilde a_i^k\) denote the VQA-normalized answer and let \(n_b\) be the number
of peers whose normalized answer is \(b\). If \(n_f=n_{\tilde a_i^0}\) and
\(n_1\geq n_2\) are the two largest counts among answers other than
\(\tilde a_i^0\), with missing counts set to zero, then focal support,
opposition support, and the opposition margin are
\begin{equation}
 F_i=\frac{n_f}{K},\qquad
 O_i=\frac{n_1}{K},\qquad
 \Delta_i=\frac{n_1-\max(n_f,n_2)}{K}.
 \label{eq:feature-vote-support}
\end{equation}
For peer centrality, we use
\begin{equation}
 m_k=\frac{1}{K-1}\sum_{\ell\neq k}p_{k\ell},\qquad
 w_k=\frac{\exp\{3(m_k-\max_j m_j)\}}
           {\sum_j\exp\{3(m_j-\max_\ell m_\ell)\}}.
 \label{eq:feature-centrality}
\end{equation}
The medoid set is \(\mathcal{M}=\arg\max_k m_k\). With peer-answer frequencies
\(\pi_b=n_b/K\), normalized vote entropy and centrality-weight entropy are
\begin{equation}
 H_i^{\mathrm{vote}}=-\frac{\sum_b\pi_b\log\pi_b}{\log K},\qquad
 H_i^{\mathrm{cent}}=-\frac{\sum_kw_k\log w_k}{\log K}.
 \label{eq:feature-entropies}
\end{equation}
Finally, the focal answer's mean normalized character-edit distance to the
peers is
\begin{equation}
 E_i=\frac{1}{K}\sum_{k=1}^{K}
 \frac{\operatorname{Lev}(\tilde a_i^0,\tilde a_i^k)}
 {\max(|\tilde a_i^0|,|\tilde a_i^k|)},
 \label{eq:feature-edit-distance}
\end{equation}
where the ratio is set to zero when both normalized strings are empty.

\paragraph{Focal confidence (1).}
The first group contains only the rank-aligned absolute focal risk,
\begin{equation}
 \phi_i^{\mathrm{focal}}=[R_{G_0}(u_i^0)].
 \label{eq:feature-focal-block}
\end{equation}

\paragraph{Answer-relation geometry (27).}
The 23 continuous coordinates are, in order,
\begin{align}
 \psi_i^{\mathrm{relation}}=\big[&D_i,I_i,A_i,O_i,\Delta_i,F_i;\nonumber\\
 &\operatorname{stat}_{\mathrm{min,max,sd}}(\{s_k\});
  \operatorname{stat}_{\mathrm{min,max,sd}}(\{p_{k\ell}:k<\ell\});\nonumber\\
 &H_i^{\mathrm{vote}};E_i;
  \operatorname{stat}_{\mathrm{min,max,median}}(\{d_k\});\nonumber\\
 &\operatorname{stat}_{\mathrm{min,max,sd}}(\{m_k\});
  \textstyle\sum_kw_kd_k;
  |\mathcal{M}|^{-1}\sum_{k\in\mathcal{M}}d_k;
  H_i^{\mathrm{cent}}\big].
 \label{eq:feature-relation-continuous}
\end{align}
Four binary coordinates encode, respectively,
\begin{equation}
 [\mathbb{1}(F_i=1),\mathbb{1}(O_i=1),
   \mathbb{1}(0<F_i<1),\mathbb{1}(F_i=0\wedge O_i<1)],
 \label{eq:feature-topologies}
\end{equation}
corresponding to unanimous support, unanimous opposition, partial support, and
fragmented opposition. Exactly one is active. Applying \(R_G\)
coordinate-wise to \(\psi_i^{\mathrm{relation}}\) and appending these indicators
gives \(\phi_i^{\mathrm{relation}}\).

\paragraph{Peer-reliability proxies (13).}
Let \(r_k=R_{G_k}(u_i^k)\), \(c_k=1-r_k\), and
\(\omega_k=c_k/\sum_jc_j\); if the denominator is zero, set
\(\omega_k=1/K\). Let
\(\mathcal{S}=\{k:\tilde a_i^k=\tilde a_i^0\}\) and
\(\mathcal{O}=\{1,\ldots,K\}\setminus\mathcal{S}\), and define maxima over an
empty set as zero. We also write
\(\mathcal{C}_{\max}=\arg\max_k c_k\) and
\(\mathcal{C}_{\min}=\arg\min_k c_k\). The ordered reliability vector is
\begin{align}
 \psi_i^{\mathrm{peer}}=\big[&
 \operatorname{stat}_{\mathrm{mean,min,max,sd}}(\{r_k\});
 \textstyle\sum_k\omega_kd_k;
 |\mathcal{C}_{\max}|^{-1}\sum_{k\in\mathcal{C}_{\max}}d_k;
 |\mathcal{C}_{\min}|^{-1}\sum_{k\in\mathcal{C}_{\min}}d_k;\nonumber\\
 &\textstyle\sum_{k\in\mathcal{O}}\omega_k;
 \max_{k\in\mathcal{S}}c_k;
 \max_{k\in\mathcal{O}}c_k;
 \max_{k\in\mathcal{O}}c_k-\max_{k\in\mathcal{S}}c_k;\nonumber\\
 &K^{-1}\textstyle\sum_k(c_k-\bar c)(d_k-\bar d);
 \max_k(c_kd_k)\big].
 \label{eq:feature-peer-block}
\end{align}
Thus this group contains both the peer-risk distribution and relation
statistics conditioned on likelihood-derived peer-confidence proxies.
Coordinate-wise alignment of \(\psi_i^{\mathrm{peer}}\) under \(G\) gives
\(\phi_i^{\mathrm{peer}}\).

\paragraph{Cross-evidence interactions (9).}
Let hats denote aligned coordinates, e.g.,
\(\widehat D_i=R_G(D_i)\), \(\widehat u_i=R_{G_0}(u_i^0)\),
\(\widehat D_{w,i}=R_G(D_{w,i})\), and let
\(\widehat O_{w,i}=R_G(\sum_{k\in\mathcal O}\omega_k)\). Peer consistency is
\(C_i=1-R_G(A_i)\). The cross-evidence group is
\begin{align}
 \phi_i^{\mathrm{cross}}=\big[&
 \widehat D_iC_i,\widehat I_iC_i,\widehat O_iC_i,
 \widehat u_i\widehat I_i,\widehat u_i\widehat O_i,
 \widehat u_i\widehat A_i;\nonumber\\
 &\widehat D_{w,i}C_i,
 \widehat D_{w,i}\widehat u_i,
 \widehat O_{w,i}\widehat u_i\big].
 \label{eq:feature-cross-block}
\end{align}
These products test whether relational evidence becomes more informative when
the focal model is uncertain, the peers are internally coherent, or the
opposing peers receive high likelihood-derived confidence.

All 37 continuous base coordinates use the average-tie percentile in
\cref{eq:iclr-rank}; answer-pattern indicators remain binary and interactions are
formed only after alignment. The intercept is not counted as a feature. The
estimator is L1 logistic regression with \(C=1\); its 50 coefficients contain
33 nonzero entries. The feature order and fitted coefficients are fixed before
target labels are accessed.

\section{Limitations and Future Work}
\label{sec:appendix-limitations}

\paragraph{Deployment cost.}
By default, \method{} queries the focal VLM and three peers once each.
Although \method{} uses less GPU time for generation than SCoOP at
\(k=10\) (\cref{sec:compute-cost}), serving multiple VLMs still incurs memory
and coordination costs. Future work could explore when to query additional
peers and how to select those most likely to uncover a focal error.

\paragraph{Correlated errors.}
The focal VLM and its peers can make the same mistake. For example, if all
four models misread a digit on a sign and return the same incorrect number,
both focal isolation and peer ambiguity are zero, just as they would be if
all four returned the correct number. In such cases, agreement alone gives
\method{} no indication that the focal answer is wrong.

\end{document}